\documentclass{article} 
\usepackage{iclr2027_conference,times}

\usepackage{hyperref}
\usepackage{url}

\usepackage{amsmath}
\usepackage{amssymb}
\usepackage{comment}
\usepackage{mathtools}
\usepackage{natbib}
\usepackage{hyperref}
\usepackage{tikz}
\usepackage{sidecap}
\usepackage{xcolor}
\usepackage{booktabs}

\usepackage{amsthm}
\usepackage[capitalise]{cleveref}

\theoremstyle{plain}
\newtheorem{theorem}{Theorem}
\newtheorem{proposition}[theorem]{Proposition}
\newtheorem{lemma}[theorem]{Lemma}
\newtheorem{corollary}[theorem]{Corollary}
\theoremstyle{definition}
\newtheorem{definition}[theorem]{Definition}
\newtheorem{assumption}{Assumption}

\theoremstyle{remark}
\newtheorem{remark}[theorem]{Remark}

\AddToHook{env/proposition/begin}{\crefalias{theorem}{proposition}}
\AddToHook{env/lemma/begin}{\crefalias{theorem}{lemma}}
\AddToHook{env/corollary/begin}{\crefalias{theorem}{corollary}}
\AddToHook{env/definition/begin}{\crefalias{theorem}{definition}}
\AddToHook{env/remark/begin}{\crefalias{theorem}{remark}}
\crefname{assumption}{Assumption}{Assumptions}
\Crefname{assumption}{Assumption}{Assumptions}
\crefname{modelchoice}{Model choice}{Model choices}
\Crefname{modelchoice}{Model choice}{Model choices}

\providecommand{\argmax}{\mathop{\mathrm{argmax}}}

\newcommand{\Ex}{\mathbb{E}}
\newcommand{\Var}{\mathbb{V}}
\newcommand{\Cov}{\mathrm{Cov}}
\newcommand{\Prob}{\mathbb{P}}
\newcommand{\Ind}{\mathbb{I}_{\Omega}}
\newcommand{\vol}{\mathrm{vol}}

\newcommand{\calC}{\mathcal{C}}
\newcommand{\calH}{\mathcal{H}}
\newcommand{\calY}{\mathcal{Y}}
\newcommand{\calN}{\mathcal{N}}

\newcommand{\calD}{\mathcal{D}}
\newcommand{\calX}{\mathcal{X}}

\newcommand{\calI}{\mathcal{I}}
\newcommand{\calR}{\mathcal{R}}

\newcommand{\calXo}{\calX_{\circ}}
\newcommand{\calXb}{\calX^{Q}_{\neq}}
\newcommand{\Yfeas}{Y_{N, \Omega}}
\newcommand{\Yfeass}{Y_{N, \Omega, s}}
\newcommand{\calHf}{\calH^{(\emptyset)}}
\newcommand{\calHz}{\calH^{(1:Q-1)}}
\newcommand{\calHR}{\calH^{(\calR)}}
\newcommand{\calHg}{\calH_{g}}
\newcommand{\hvi}{\delta V}
\newcommand{\HVI}{\mathrm{HVI}}
\newcommand{\HVIQ}{\mathrm{HVI}^{(Q)}}
\newcommand{\Dq}[1]{\Delta^{(#1)}}
\newcommand{\pS}[2]{p_{\Omega}^{(#1)}(#2)}
\newcommand{\pSZ}[1]{p_{\Omega}^{(#1)}}
\newcommand{\pfeas}[1]{\pS{Q}{#1}}
\newcommand{\pcond}{\pfeas{\calHg}}
\newcommand{\pmarg}{\pSZ{Q}}
\newcommand{\indQ}{\Ind^{(Q)}}
\newcommand{\indQs}{\mathbb{I}_{\Omega, s}^{(Q)}}
\newcommand{\lhard}{\mathrm{hard}}
\newcommand{\lsoft}{\mathrm{sig}}
\newcommand{\lmarg}{\mathrm{marg}}
\newcommand{\lrb}{\mathrm{RB}}
\newcommand{\uhard}{u_{\lhard}}
\newcommand{\urb}{u_{\lrb}}
\newcommand{\umarg}{u_{\lmarg}}
\newcommand{\usoft}{u_{\lsoft}}
\newcommand{\qrun}{q_{\mathrm{run}}}

\newcommand{\varn}{\sigma^{2}_{\epsilon}}
\newcommand{\veczero}{\boldsymbol{0}}
\newcommand{\vecf}{\boldsymbol{f}}
\newcommand{\vecg}{\boldsymbol{g}}

\newcommand{\vecx}{\boldsymbol{x}}
\newcommand{\xopt}{\vecx_{\mathrm{opt}}}
\newcommand{\vecy}{\boldsymbol{y}}
\newcommand{\vecz}{\boldsymbol{z}}
\newcommand{\vecr}{\boldsymbol{r}}
\newcommand{\vecc}{\boldsymbol{c}}
\newcommand{\veceps}{\boldsymbol{\varepsilon}}
\newcommand{\vecmu}{\boldsymbol{\mu}}
\newcommand{\relu}{\texttt{relu}}

\renewcommand{\eqref}[1]{Eq.~(\ref{#1})}
\newcommand{\pcondbody}{p^{(Q)}_{\mathrm{RB}}}
\newcommand{\pcondsbody}{p^{(Q)}_{\mathrm{RB},s}}
\newcommand{\pmargbody}{p^{(Q)}_{\mathrm{marg}}}

\newcommand{\alphacand}{\alpha_{\mathrm{cand}}}
\newcommand{\alphahatrbS}{\hat{\alpha}_{\mathrm{RB},S}}
\newcommand{\alphahatmargS}{\hat{\alpha}_{\mathrm{marg},S}}
\newcommand{\alphahatsigS}{\hat{\alpha}_{\mathrm{sig},S}}
\newcommand{\marg}{\mathbb{P}[g(\vecx) \preceq \veczero_L]}
\newcommand{\vecxQ}{\vecx^{(Q)}}
\newcommand{\vecfQ}{\vecf^{(Q)}}
\newcommand{\vecgQ}{\vecg^{(Q)}}

\newcommand{\smashsmall}[1]{\smash{\small #1}}
\newcommand{\smashmini}[1]{\smash{\scriptsize #1}}
\newcommand{\plotdiamond}{\mathord{\rotatebox[origin=c]{45}{\scalebox{0.8}{$\blacksquare$}}}}

\definecolor{DarkRed}{HTML}{8B0000}
\definecolor{DarkBlue}{HTML}{0000FF}
\definecolor{GPPurple}{HTML}{503D7A}
\definecolor{BabaOrange}{HTML}{E69F00}
\definecolor{BabaSkyblue}{HTML}{56B4E9}
\definecolor{BabaGreen}{HTML}{009E73}
\definecolor{BabaYellow}{HTML}{F0E442}
\definecolor{BabaBlue}{HTML}{0072B2}
\definecolor{BabaRed}{HTML}{D55E00}
\definecolor{BabaPink}{HTML}{CC79A7}

\newenvironment{proofsketch}{\begin{proof}[Proof Sketch]}{\end{proof}}

\title{No Sigmoid Required: Exact Feasibility for Constrained $q$EHVI}

\author{%
    Shuhei Watanabe \thanks{Equal Contribution.} \\
    SB Intuitions Corp. \\
    Tokyo, Japan \\
    \texttt{shuhei.watanabe@sbintuitions.co.jp} \\
    \And
    Kaito Baba \textsuperscript{$\ast$} \\
    The University of Tokyo \\
    Tokyo, Japan \\
    \texttt{baba-kaito662@g.ecc.u-tokyo.ac.jp} \\
}

\iclrfinalcopy 
\begin{document}

\maketitle

\begin{abstract}
    Constrained multi-objective optimization is essential for engineering design, requiring sample-efficient batch evaluation strategies due to costly simulations.
    Although Bayesian optimization using $q$CEHVI is highly effective, estimating its probability of feasibility (PoF) relies on a sigmoid relaxation, which introduces bias and a tunable parameter.
    Na\"ive marginalization can eliminate the sigmoid, but we find that it can lead to overestimation of the acquisition function for $Q>1$ when running points are spatially concentrated.
    This paper theoretically analyzes this error's source and derives an unbiased, low-variance Rao-Blackwellized (RB) estimator that replaces the candidate feasibility indicator with its exact conditional expectation.
    Using a synthetic problem that reproduces a concentrated scenario, we first verify that the RB approach suppresses the overestimation in the infeasible region.
    Furthermore, our approach resolves the sigmoid-induced PoF overestimation, improving sample efficiency near the feasibility boundary.
    Experiments on real-world benchmark problems demonstrate that our method yields stable performance, eliminating the parameter sensitivity of the sigmoid relaxation.
\end{abstract}

\section{Introduction}
\label{sec:introduction}

Constrained multi-objective optimization (CMO) is pervasive in engineering design configurations.
It arises whenever a configuration must satisfy various physical, performance, and manufacturing constraints while balancing competing objectives like safety versus efficiency and cost versus performance.
Examples include structural design~\citep{coello2005multiobjective,ray2002swarm}, mechanical design~\citep{farhang2002entropy,deb2006innovization}, automotive and marine engineering~\citep{jain2013evolutionary,parsons2004formulation}, and civil infrastructure planning~\citep{ray2001multiobjective}.
Since evaluating these configurations often requires costly simulations or physical tests, candidate configurations are typically evaluated in parallel as a batch.
This motivates the need for an efficient batch suggestion strategy that quickly identifies feasible Pareto-optimal configurations.

While CMO has historically been led by the evolutionary algorithm community~\citep{coello2002theoretical,liang2022survey,rahimi2023review}, recent studies claim that Bayesian optimization (BO) is more sample-efficient than evolutionary algorithms~\citep{shahriari2015taking,daulton2022multi,renganathan2023qpots}, driving the emerging adoption of BO in CMO~\citep{hernandez2015predictive,daulton2020differentiable,ament2023unexpected}.
BO generally quantifies the promise of each configuration choice using an acquisition function (AF).
Some of the most widely adopted AFs belong to the expected improvement family~\citep{ament2023unexpected}, such as constrained expected hypervolume improvement (CEHVI) for CMO, which computes the product of the probability of feasibility (PoF) and the expected hypervolume improvement (EHVI)~\citep{daulton2020differentiable}.
CEHVI can be extended to the batch suggestion scenario, where a batch of configurations, called a \emph{$q$-batch}, is run in parallel.
The resulting AF is referred to as \emph{$q$CEHVI}.
Despite its sample efficiency, the PoF term in $q$CEHVI is estimated using a combination of Monte Carlo (MC) over fantasy samples~\citep{wilson2017reparameterization,balandat2020botorch} and soft operators for differentiability~\citep{daulton2020differentiable}, thereby introducing bias and a tunable parameter.

\begin{figure}[t]
  \centering
  \includegraphics[width=0.98\linewidth]{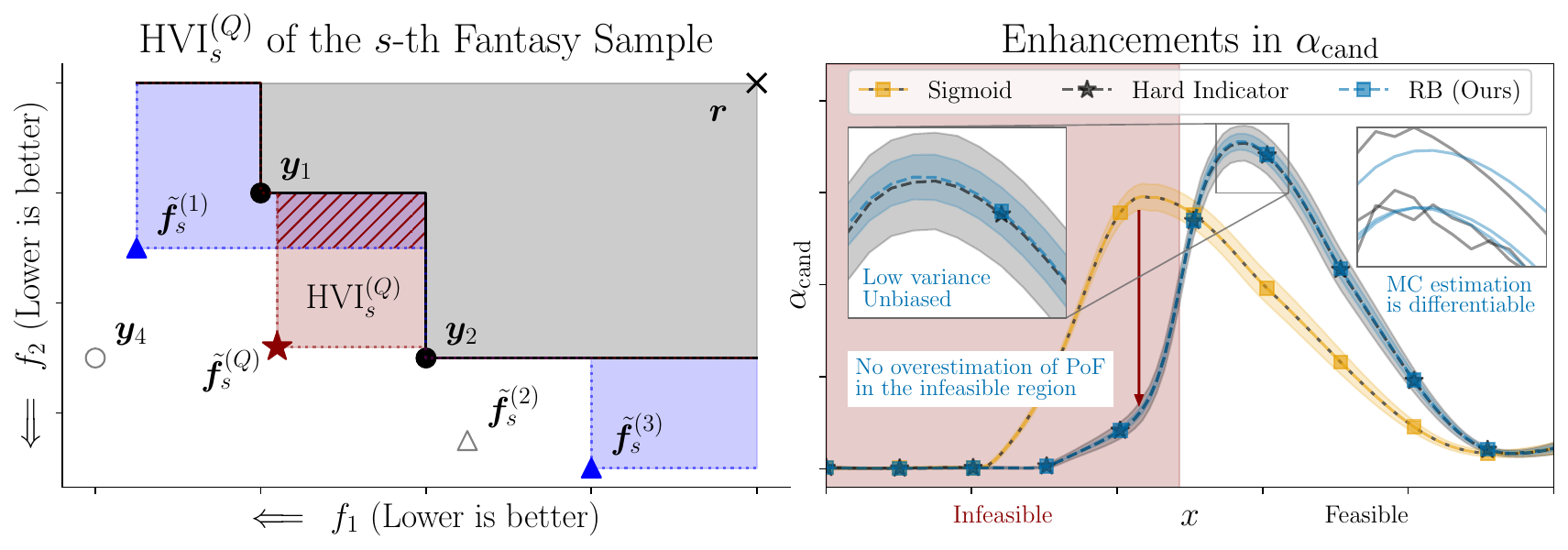}

  \vspace{-3mm}
  \caption{
    \textbf{Left}: Visualization of the HVIs \textcolor{DarkRed}{$\smash{\HVIQ_s}$} and \textcolor{DarkBlue}{\smash{$\HVI(\vecf^{(1:Q-1)}_{\Omega,s} | \Yfeas)$}}, computed from the candidate fantasy sample (\textcolor{DarkRed}{$\bigstar$}) and the $s$-th feasible fantasy sample (\textcolor{DarkBlue}{$\blacktriangle$}) respectively, against the observed Pareto solutions (\raisebox{-0.15em}{\scalebox{1.5}{$\bullet$}}).
    The gray hollow objects denote infeasibility.
    Only the red shaded area changes by \smash{\small $\vecxQ$}.
    $\smash{\small \HVIQ_s}$ obtains the hatched area when $\smash{\small \tilde{\vecf}^{(1)}_s}$ is infeasible---the error source of the na\"ive approach discussed in \Cref{sec:motivating-marginalization}.
    \textbf{Right}: Conceptual AF comparison between \textcolor{BabaBlue}{our approach} and \textcolor{BabaOrange}{the sigmoid approach} against the ground truth (black dashed).
    The light-shaded bands represent the standard deviation of the MC estimations of $\alphacand$.
    The \textbf{left inset} shows that our approach matches the hard indicator mean, which is the asymptotic ground truth.
    Meanwhile, the sigmoid approach overestimates in the infeasible region, which can hurt performance (\Cref{sec:sigmoid-vs-rb}).
    The \textbf{right inset} shows that our MC estimation is differentiable unlike ground truth.
  }
  \label{fig:conceptual}

  \vspace{-3mm}
\end{figure}

Although na\"ive marginalization can, in principle, eliminate both the sigmoid relaxation and its temperature parameter from $q$CEHVI, it fails to converge to the exact AF value for batch size $Q > 1$.
In this paper, we first analyze that the potential bias of the AF value by na\"ive marginalization attributes to the candidate strongly correlated with spatially concentrated running points.
Our analysis shows that the failure arises because na\"ive marginalization discards the dependence between the candidate's HVI and feasibility induced by the running-point fantasy samples.
Given the analysis, we propose to apply Rao Blackwellization (RB) that conditions the candidate's PoF on these fantasy samples to preserve the dependence, while removing the relaxed feasibility indicator.
We prove that the RB estimator of $q$CEHVI is unbiased, low-variance, and pathwise differentiable, which facilitates gradient-based AF optimization, as visualized in \Cref{fig:conceptual} (\textbf{Right}).

Beyond these theoretical guarantees, our formulation yields empirical advantages.
We first confirm on a synthetic problem that our approach resolves the overestimation issue for a large batch size.
Furthermore, we find that the sigmoid bias hinders efficient search near the feasibility boundary.
In contrast, our unbiased estimator enables aggressive search near the feasibility boundary stably, a critical factor for overall optimization performance~\citep{picheny2014stepwise,liu2022handling,tian2024boundary}.
Notably, our formulation, combined with \emph{sequential greedy} batch selection and independence among objectives and constraints---both widely used in practice~\citep{gardner2014bayesian,hernandez2016predictive,eriksson2021scalable,watanabe2022c,wilson2018maximizing,daulton2020differentiable}---is \emph{computable without numerical integration}.
Finally, the real-world design experiments demonstrate that our method delivers stable performance compared to the $q$CEHVI with the sigmoid relaxation, whose efficacy depends on the temperature parameter.

In summary, our contributions are the following:
(1) We show that the na\"ive approach, exact at $Q=1$, can become biased for $Q>1$ due to the dependence induced by running-point fantasy samples, and characterize its failure mode.
(2) We derive an unbiased, low-variance, pathwise-differentiable estimator of $q$CEHVI that preserves the dependence via conditional PoF.
(3) We show that removing the sigmoid relaxation improves sample efficiency near the feasibility boundary.
(4) We demonstrate the RB approach's stability across real-world benchmark problems.

\vspace{-2mm}
\section{Background \& Related Work}
\label{sec:background}
\vspace{-1mm}

\subsection{Problem Setup \& Notations}
\label{sec:problem-setup}
\vspace{-1mm}

We consider $M$ black-box objectives to be minimized, $f(\vecx) \coloneqq (f_1(\vecx), \ldots, f_M(\vecx))$, and $L$ black-box constraints, $g(\vecx) \coloneqq (g_1(\vecx), \ldots, g_L(\vecx)) \preceq \veczero_L$, over a search space $\calX \subseteq \mathbb{R}^d$, where $\preceq$ denotes the elementwise order.
Constraint thresholds are absorbed into $\vecg$, so the feasible region is $\Omega \coloneqq \{\vecx \in \calX \mid g(\vecx) \preceq \veczero_L\}$.
After $N$ evaluations, the history is $\calD_N \coloneqq \{(\vecx_n, \vecy_n, \vecc_n)\}_{n=1}^{N}$, where $\vecy_n = f(\vecx_n) + \veceps_{f,n} \in \mathbb{R}^M$ and $\vecc_n = g(\vecx_n) + \veceps_{g,n} \in \mathbb{R}^L$ are possibly noisy objective and constraint observations.
Note, however, that a \emph{large} noise setup, i.e., $q$CNEHVI~\citep{daulton2021parallel}, is beyond the scope of our study.
Denote the feasible objective set as $\Yfeas \coloneqq \{\vecy_n \in Y_N \mid \vecc_n \preceq \veczero_L\}$ where $Y_N \coloneqq \{\vecy_n\}_{n=1}^N$.
Given a finite reference point $\vecr \in \mathbb{R}^M$ that is componentwise worse than the objective vectors of interest, the dominated feasible hypervolume (HV) of a finite set $\Yfeas$ is
{
  \small
$
  V(\Yfeas, \vecr)
  \coloneqq
  \vol(\bigcup_{\vecy \in \Yfeas} [\vecy, \vecr))
  \label{eq:hypervolume}
$
}.
We model the latent vectors $(\vecf, \vecg)$ with a Gaussian process (GP) posterior conditioned on $\calD_N$.
Unless stated otherwise, all probabilities and expectations below are taken with respect to this posterior, and the conditioning on $\calD_N$ is suppressed.
We further denote a batch by \smashsmall{$\vecx^{(1:Q)} \coloneqq (\vecx^{(1)}, \ldots, \vecxQ) \in \calX^Q$} for $q$-batch BO and its latent vectors by $\vecf^{(q)} \coloneqq f(\vecx^{(q)})$ and $\vecg^{(q)} \coloneqq g(\vecx^{(q)})$ for $q \in [Q]$.
The $q$-batch setup selects a batch of $Q$ points per iteration.
Evaluation of the selected points begins asynchronously, without waiting for the entire batch to be assembled.
While under evaluation, these are referred to as \emph{running} points.

\vspace{-1mm}
\subsection{Batched Constrained Multi-Objective Bayesian Optimization}
\label{sec:batched-cmo-bo}
\vspace{-1mm}

Given the history $\calD_N$, BO iteratively selects the next configuration $\xopt \in \argmax_{\vecx \in \calX} \alpha(\vecx)$ where $\alpha$ is the AF, most commonly drawn from the expected improvement family~\citep{ament2023unexpected}.
The multi-objective variant with $Q = 1$ is the EHVI, $\Ex[\HVI(\{f(\vecx)\} | Y_N)]$ where $\HVI(A^\prime | A) \coloneqq V(A \cup A^\prime, \vecr) - V(A, \vecr)$ is the HV improvement (HVI).
Under outcome constraints, the HVI is multiplied by the feasibility indicator as $\HVI(\{f(\vecx)\} | \Yfeas)\mathbb{I}[g(\vecx) \preceq \veczero_L]$, so that an infeasible point contributes no improvement~\citep{gardner2014bayesian,gelbart2014bayesian,feliot2017bayesian,daulton2020differentiable}.
CEHVI averages this quantity over the posterior, namely $\alpha(\vecx) \coloneqq \Ex[\HVI(\{f(\vecx)\} | \Yfeas)\mathbb{I}[g(\vecx) \preceq \veczero_L]]$, to select the next point for evaluation.
Although \citet{deng2025expected} proposed an analytical form of $q$EHVI, introducing either the log-transformation~\citep{ament2023unexpected} or outcome constraints breaks this exact formulation.
If objectives and constraints are mutually independent, the AF factorizes as $\alpha(\vecx) = \Ex[\HVI(\{f(\vecx)\} | \Yfeas)] \marg$.
The independence among constraints is a common choice in prior work~\citep{gardner2014bayesian,gelbart2014bayesian,hernandez2015predictive,eriksson2021scalable,watanabe2022c}, enabling the joint PoF to further factorize \smashsmall{$\marg = \prod_{l=1}^{L}\mathbb{P}[g_l(\vecx) \leq 0]$}.
\citet{zhang2023dependence} recently recommended independent modeling, as joint modeling did not provide a meaningful performance advantage in their study.

\vspace{-2mm}
For $Q>1$, $q$CEHVI is computed as $\Ex[\HVI(\vecf^{(1:Q)}_\Omega | \Yfeas)]$ where $\vecf^{(1:q^\prime)}_\Omega \coloneqq \{\vecf^{(q)} \mid \vecg^{(q)} \preceq \veczero_L, q \in [q^\prime]\}$.
\citet{daulton2021parallel} formulated $q$CEHVI specifically for the sequential greedy scenario where $\vecx^{(1:Q-1)}$ are fixed running points and $\vecxQ$ is the candidate to be selected.
The full batch HVI then decomposes as
\begin{equation}
  \HVI(\vecf^{(1:Q)}_\Omega \mid \Yfeas)
  = \underbrace{
    \HVI(\vecf^{(1:Q-1)}_\Omega \mid \Yfeas)
  }_{=\mathrm{constant\,w.r.t.\,}\vecxQ}
  + \underbrace{
    \HVI(\{\vecfQ\} \mid \Yfeas \cup \vecf^{(1:Q-1)}_\Omega)
  }_{=\HVIQ}
  \,\underbrace{
    \mathbb{I}[\vecgQ \preceq \veczero_L]
  }_{=\indQ},
  \label{eq:background-hvi-decomposition}
\end{equation}
where the first term is the running-only HVI and the second is the candidate's actual contribution.
Here, \smash{$\HVIQ$} is the additional HVI that the candidate would contribute if feasible, and \smash{$\indQ$} is its feasibility indicator.
Since the first term is constant with respect to \smash{$\vecxQ$}, only the candidate's EHVI needs to be maximized.
\Cref{fig:conceptual} (\textbf{Left}) intuitively visualizes the formulation.
Using this formulation, \citet{daulton2021parallel} enabled calculating $q$CEHVI in polynomial time instead of the original exponential time~\citep{daulton2020differentiable}.
Empirical evidence indicates that sequential greedy achieves better sample efficiency than joint optimization, as solving lower-dimensional steps avoids a high-dimensional problem~\citep{wilson2018maximizing,wada2019bayesian,daulton2020differentiable}.

Empirically, the candidate's EHVI \smash{$\alphacand \coloneqq \Ex[\HVIQ\indQ]$} is calculated using the MC estimator \smashsmall{$\frac{1}{S}\sum_{s=1}^{S}\HVIQ_s \indQs$}, where \smashsmall{$\HVIQ_s$} and \smashsmall{$\indQs$} are the additional HVI and feasibility indicator computed from the candidate's $s$-th fantasy sample from the posterior, \smashsmall{$\tilde{\vecf}_s^{(Q)}$} and \smashsmall{$\tilde{\vecg}_s^{(Q)}$}.
Since the hard indicator \smashsmall{$\indQs$} has zero derivatives with respect to the sampled constraint values almost everywhere, \citet{daulton2021parallel} replaced it with the sigmoid weight \smashsmall{$w^{(Q)}_{\tau,s} \coloneqq \prod_{l=1}^{L} \varsigma(-\tilde{g}^{(Q)}_{s,l}/\tau)$}, where \smashsmall{$\varsigma(t) \coloneqq (1 + \exp(-t))^{-1}$} is a sigmoid function and $\tau>0$ controls the sharpness of the approximation.
This gives the relaxed MC estimator of the candidate's EHVI
\smashsmall{$\frac{1}{S}\sum_{s=1}^{S} \HVIQ_s w^{(Q)}_{\tau,s}$}.
Despite its differentiability, the soft PoF term \smashsmall{$w^{(Q)}_{\tau,s}$} is a biased estimator of the hard indicator \smashsmall{$\indQs$}, and the temperature parameter $\tau$ needs to be tuned.
Following \citet{ament2023unexpected}, who discuss the performance advantages of the log-transformed AF, we optimize $\log \alphacand$ during the AF optimization, but $\alphacand$ consistently represents the raw value throughout this paper.
By contrast, for $Q > 1$, \citet{daulton2020differentiable,ament2023unexpected} reported no known analytical expressions and instead used joint MC estimation.
\Cref{sec:method} shows that the candidate's PoF can nevertheless be integrated out exactly.

\section{Marginalization Can Eliminate Sigmoid from \texorpdfstring{$q$}{q}CEHVI}
\label{sec:method}

\vspace{-2mm}

We analyze two sources of bias in estimating $q$CEHVI and explain how our proposed method addresses both.
First, the sigmoid approach introduces relaxation bias, which can overestimate the AF value even when predictions are confidently infeasible (\Cref{prop:method-sigmoid-smoothing-bias}).
Second, na\"ive marginalization removes the sigmoid bias but introduces the marginal-PoF bias by ignoring correlations within the batch (\Cref{thm:method-marginal-pof-bias}).
To resolve both issues, we employ Rao-Blackwellization (RB).
\Cref{thm:method-conditional-feasibility-exactness} establishes (i) exactness, (ii) differentiability almost everywhere, and (iii) variance reduction compared to the hard-indicator approach.
We examine the practical implications of these properties in \Cref{sec:experiments}.
Note that the theoretical discussion uses sequential greedy for notational simplicity, but our results generalize without the restriction as stated in \Cref{sec:practical}.
See \Cref{app:theories} for details, including a summary of PoF forms under different assumptions (\Cref{tab:assumption-cases}) and the general theory.

\vspace{-1mm}
\subsection{Marginal PoF Fails under Batch-Induced Dependence}
\label{sec:motivating-marginalization}
\vspace{-1mm}

\citet{daulton2020differentiable} computed the expected candidate's HVI $\alphacand$ under $Q = 1$ and independence between constraints and objectives by:
\begin{equation}
  \alphacand(\vecx) = \Ex[\HVI(\{\vecf\} \mid \Yfeas)\mathbb{I}[\vecg \preceq \veczero_L]] = \Ex[\HVI(\{\vecf\} \mid \Yfeas)]
    \Prob[\vecg \preceq \veczero_L],
\end{equation}
while they proposed the sigmoid approach for $Q > 1$ due to the exact form's analytical intractability.
Na\"ively, this formula is extended to \smashsmall{$\Ex[\HVIQ]\Ex[\indQ] = \Ex[\HVIQ]\pmargbody$} where $\smash{\pmargbody}\coloneqq \Prob[\smash{\vecgQ} \preceq \veczero_L]$ is the marginal PoF.
However, we show that this intuition does not generalize to $Q > 1$.
\begin{proposition}[Marginal-PoF Bias: Marginal PoF Ignores Dependence on Running Points]
  \label{thm:method-marginal-pof-bias}
  For any fixed batch, \smashsmall{$\alphahatmargS \coloneqq \pmargbody \frac{1}{S} \sum_{s=1}^{S} \HVIQ_s$} has the following bias:

  \vspace{-3mm}
  \begin{equation}
      \Ex[\alphahatmargS] - \alphacand
      = -\Cov\bigl[\HVIQ,\ \indQ\bigr].
  \end{equation}
\end{proposition}

\vspace{-3mm}
\begin{proofsketch}
  As \smashsmall{$\pmargbody\!=\!\Ex[\indQ]$} and \smashsmall{$\Ex[\alphahatmargS]\!=\!\Ex[\HVIQ]\pmargbody$}, subtracting \smashsmall{$\alphacand\!=\!\Ex[\HVIQ\indQ]$} gives the identity.
\end{proofsketch}

\vspace{-3mm}
See \Cref{thm:pof-bias-covariance} and \Cref{rem:bias-estimator} for a more formal treatment.
\Cref{thm:method-marginal-pof-bias} shows that the covariance between \smashsmall{$\HVIQ$} and \smashsmall{$\indQ$} induces bias in the estimation.
As stated in \Cref{prop:pof-bias-sign} and \Cref{rem:sign-cases}, \emph{overestimation} is typical when the candidate lies near the running points.
More concretely, when a running point is feasible, i.e., \smashsmall{$\vecg^{(q)} \preceq \veczero_L$}, and \smashsmall{$\vecfQ \simeq \vecf^{(q)}$}, \smashsmall{$\HVIQ$} is significantly reduced.
For example, in \Cref{fig:conceptual} (\textbf{Left}), since \smashsmall{$\vecf^{(1)}_s$} is feasible, the hatched area does not contribute to \smashsmall{$\HVIQ$}.
The contribution reduction is more significant when \smashsmall{$\vecf^{(Q)}_s \simeq \vecf^{(1)}_s$}.
This example illustrates that the optimal candidate depends on the constraint latent vectors at the running points.
\Cref{prop:pof-exactness-cases} details that $Q = 1$ is a sufficient condition for zero marginal PoF bias.
We discuss the solution to this issue and demonstrate the fix on a synthetic problem.

\begin{figure}[t]
  \centering
  \hspace*{-1.1mm}\includegraphics[width=1.04\linewidth]{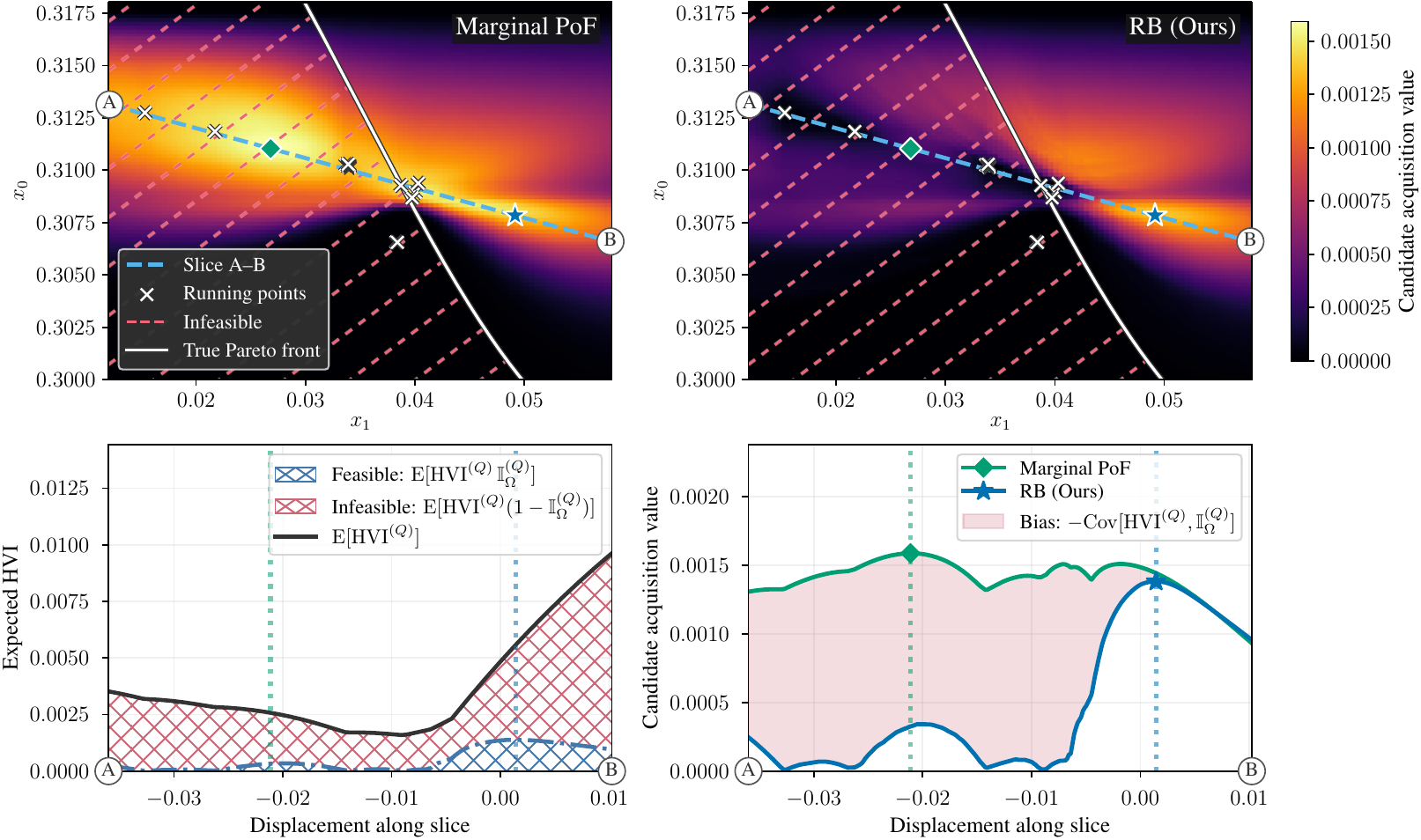}

  \vspace{-3mm}
  \caption{
    Marginal-PoF bias on TNK~\citep{tanaka1995ga} with $Q=16$ and $15$ running points (shown by white $\times$).
    The slice A-B connects two maxima marked by \textcolor{BabaBlue}{$\bigstar$} for $\alphahatrbS$ and \textcolor{BabaGreen}{$\plotdiamond$} for \smash{$\alphahatmargS$}.
    \textbf{Top:} AF landscapes (brighter indicates a higher value).
    \smash{$\alphahatmargS$} (\textbf{Top Left}) exhibits high AF values near the region where the running points are concentrated, while \smash{$\alphahatrbS$} (\textbf{Top Right}) does not.
    \textbf{Bottom Left:} \textcolor{DarkRed}{Infeasible} and \textcolor{BabaBlue}{feasible} EHVIs along the slice.
    The vertical dashed lines represent the maxima locations (\textcolor{BabaBlue}{$\bigstar$}, \textcolor{BabaGreen}{$\plotdiamond$}) in the top panels.
    The overestimation is caused by incorrectly counting part of the infeasible EHVI as feasible EHVI.
    \textbf{Bottom Right:} AF values along the slice.
    The blue line is identical to the feasible EHVI line in \textbf{Bottom Left}.
    Roughly speaking, \textcolor{BabaGreen}{\smash{$\alphahatmargS$}} incorrectly weights the infeasible EHVI near \textcolor{BabaGreen}{$\plotdiamond$} by overestimating the PoF there.
    Given infeasible fantasy samples at the running points, \textcolor{BabaBlue}{\smashsmall{$\alphahatrbS$}} calibrates the PoF downward, suppressing the AF value near \textcolor{BabaGreen}{$\plotdiamond$}.
    The shaded area represents \textcolor{DarkRed}{the bias \smashsmall{$-\Cov[\HVIQ,\indQ]$}}.
  }
  \label{fig:tnk-q16-pof-landscape}

  \vspace{-2mm}
\end{figure}

\vspace{-2mm}
\subsection{Rao-Blackwellization---Eliminating Sigmoid without Bias}
\label{sec:remove-sigmoid-by-rb}
\vspace{-2mm}

\Cref{thm:method-marginal-pof-bias} revealed that the bias arises from the dependence between the candidate's HVI and PoF induced by the running-point fantasy samples.
Denote \smashsmall{$Z \coloneqq (\vecf^{(1:Q)},\vecg^{(1:Q-1)})$} as the latent vectors except the candidate's constraint latent vector \smashsmall{$\vecgQ$}, and assume finiteness of an arbitrary moment \smashsmall{$\Ex[(\HVIQ)^k] < \infty$}.
We apply \emph{Rao-Blackwellization} (RB) to obtain the \emph{conditional} PoF \smashsmall{$\pcondbody \coloneqq \Prob[\vecgQ \preceq \veczero_L | Z]$} and take the average of \smashsmall{$\pcondsbody \HVIQ_s$} for each joint fantasy sample $Z_s$:

\vspace{-4mm}
\begin{equation}
  \alphahatrbS
  \coloneqq
  \frac{1}{S}\sum_{s=1}^{S}
  \HVIQ_s \pcondsbody,
  \label{eq:method-rb-estimator}
\end{equation}

\vspace{-3mm}\noindent
where \smashsmall{$\pcondbody$} is also Gaussian, thanks to the closed-form normality of Gaussian distributions.
This formulation integrates out the candidate's constraint latent vector, while the running points' fantasy sample remains to determine \smashsmall{$\HVIQ_s$}.
Each HVI is therefore weighted by the candidate's conditional PoF, preserving the dependence lost when using the marginal PoF.
The following theorem shows that \eqref{eq:method-rb-estimator} yields an unbiased sample average, unlike \smash{$\alphahatmargS$}, while retaining the differentiability that the hard indicator approach lacks and achieving lower variance than it:
\begin{theorem}[RB Is a Differentiable Unbiased Estimator of $\alphacand$ with Lower Variance]
  \label{thm:method-conditional-feasibility-exactness}
  For any fixed batch, the following holds:

  \vspace{-2.5mm}
  \begin{enumerate}
    \item [(i)] \textbf{Exactness}: the MC estimator in \eqref{eq:method-rb-estimator} satisfies $\Ex\!\left[\alphahatrbS\right] = \alphacand$,

    \vspace{-1.5mm}
    \item [(ii)] \textbf{Differentiability}: $\hat{\alpha}_{\mathrm{RB},S}$ is locally Lipschitz and differentiable almost everywhere, with

    \vspace{-5mm}
  \begin{equation}
    \nabla_{\vecxQ}\hat{\alpha}_{\mathrm{RB},S}
    = \frac{1}{S}\sum_{s=1}^{S}
    \left(
      \pcondsbody\nabla_{\vecxQ}\HVIQ_s
      + \HVIQ_s\nabla_{\vecxQ}\pcondsbody
    \right),
    \label{eq:method-candidate-gradient}
  \end{equation}

  \vspace{-3mm}
  \item [(iii)] \textbf{Variance reduction}: \smashsmall{$\Var[\HVIQ\indQ] - \Var[\HVIQ\pcondbody] = \Ex[(\HVIQ)^2\pcondbody(1-\pcondbody)] \geq 0$}.
  \end{enumerate}
\end{theorem}

\vspace{-3mm}
\begin{proofsketch}
  (i) The additional HVI is a function of $Z$, and \smashsmall{$\Ex[\indQ \mid Z] = \pcondbody$}.
  Hence,
  \begin{equation}
    \smash{\Ex[\HVIQ\indQ \mid Z]
    = \HVIQ\Ex[\indQ \mid Z]
    = \HVIQ\pcondbody.}
    \label{eq:method-rb-conditional-expectation}
  \end{equation}

  \vspace{-3mm}\noindent
  Taking expectations gives \smashsmall{$\Ex[\HVIQ\pcondbody]=\alphacand$}, and linearity of expectation yields the result.

  \vspace{-1mm}
  (ii) The conditional PoFs and Cholesky-generated fantasy samples are continuously differentiable.
  Since fixed fantasy fronts make each HVI locally Lipschitz in \smashsmall{$\vecxQ$}, the result follows from Rademacher's theorem and the product rule.

  \vspace{-1mm}
  (iii) Conditional on $Z$, the additional HVI is fixed and \smashsmall{$\indQ$} is Bernoulli with success probability \smashsmall{$\pcondbody$}.
  Hence, we have
  \smashsmall{
  $
    \Var\big[\HVIQ\indQ \mid Z\big]
    = (\HVIQ)^2\pcondbody(1-\pcondbody)
  $
  }.
  The law of total variance, together with the conditional-expectation identity in \eqref{eq:method-rb-conditional-expectation}, gives the result.
\end{proofsketch}

\vspace{-3mm}
More formal treatments for Results (i)-(iii) are discussed in \Cref{thm:exact-rb,thm:pathwise-gradients,thm:variance-gap}, respectively.
\Cref{thm:method-conditional-feasibility-exactness} showed that $q$CEHVI can be correctly estimated even without a sigmoid for $Q > 1$, while keeping the differentiability.
Moreover, our approach reduces variance compared to the hard indicator-based approach as a byproduct,
which \Cref{fig:variance-reduction-slices} in \Cref{app:theories} confirms.

\vspace{-1mm}
We now empirically walk through when the na\"ive approach is pathological, and how RB alleviates the issue.
\Cref{fig:tnk-q16-pof-landscape} shows the scenario where the marginal-PoF bias degrades optimization performance for $Q = 16$.
The top panels visualize the AF landscapes for the na\"ive approach (\textbf{Left}) and our approach (\textbf{Right}) with the shared set of running points represented by the white cross marks.
This example reproduces spatially concentrated running points, commonly observed for large batch sizes.
The pitfall here is that the na\"ive approach incorrectly yields a high AF value in the infeasible region due to the overestimation.
\Cref{fig:tnk-q16-pof-landscape} (\textbf{Bottom Left}) shows EHVI (solid black) and its breakdown.
Since we need to consider the constraints along with EHVI, our interest is the blue shaded area.
Although our approach correctly computes its unbiased estimate, the na\"ive approach ends up with the overestimation shaded red in \Cref{fig:tnk-q16-pof-landscape} (\textbf{Bottom Right}).

The bias essentially comes from disregarding a fantasy sample's feasibility.
For example, the shaded area in \Cref{fig:conceptual} (\textbf{Left}) cuts off a part of the potential candidate's EHVI, if \smashmini{$\tilde{\vecf}_s^{(1)}$} is feasible.
Since \smashmini{$\tilde{\vecf}_s^{(1)}$} and \smashmini{$\tilde{\vecf}_s^{(Q)}$} are close to each other, the candidate point is likely feasible.
Although the potential candidate's EHVI becomes larger when running points nearby are infeasible, the candidate is likely infeasible at such a point, leading to \smashsmall{$\indQ = 0$}.
Disregarding this intuition is indeed the source of the overestimation.
Mathematically speaking, a fantasy sample is drawn from a joint GP posterior, inducing high correlation in the feasibility among concentrated points.
Therefore, the posterior at the candidate point has to consider the correlation with the running points.
The RB approach does so by conditioning the fantasy sample, identifying the maximum feasible HVI near \textcolor{BabaBlue}{$\bigstar$}.
By contrast, since \smashsmall{$\alphahatmargS$} scales \smashsmall{$\HVIQ$} by \smashsmall{$\pmargbody$}, which does not change regardless of which running point is infeasible, it cannot tell the two maxima apart and inherits the infeasible EHVI's magnitude near \textcolor{BabaGreen}{$\plotdiamond$}, changing its maximizer as explained in \Cref{rem:argmax-differs-by-marginal-pof}.
The shaded bias term \smashsmall{$-\Cov[\HVIQ, \indQ]$} in \Cref{fig:tnk-q16-pof-landscape} (\textbf{Bottom Right}) confirms this directly.
\Cref{rem:bias-estimator} discusses that the upper bound of the marginal-PoF bias is large at the region where the marginal PoF or \smashsmall{$\HVIQ$} is uncertain.
Our approach provides a robust estimator that stabilizes optimization under uncertainty.

\vspace{-1mm}
\subsection{Sigmoid Bias Hinders Efficient Search Near the Feasibility Boundary}
\label{sec:sigmoid-vs-rb}
\vspace{-1mm}

\begin{figure}[t]
  \centering
  \begin{minipage}[t]{0.5\linewidth}
    \vspace{0pt} 
    \hspace*{-4mm}\includegraphics[width=1.085\linewidth]{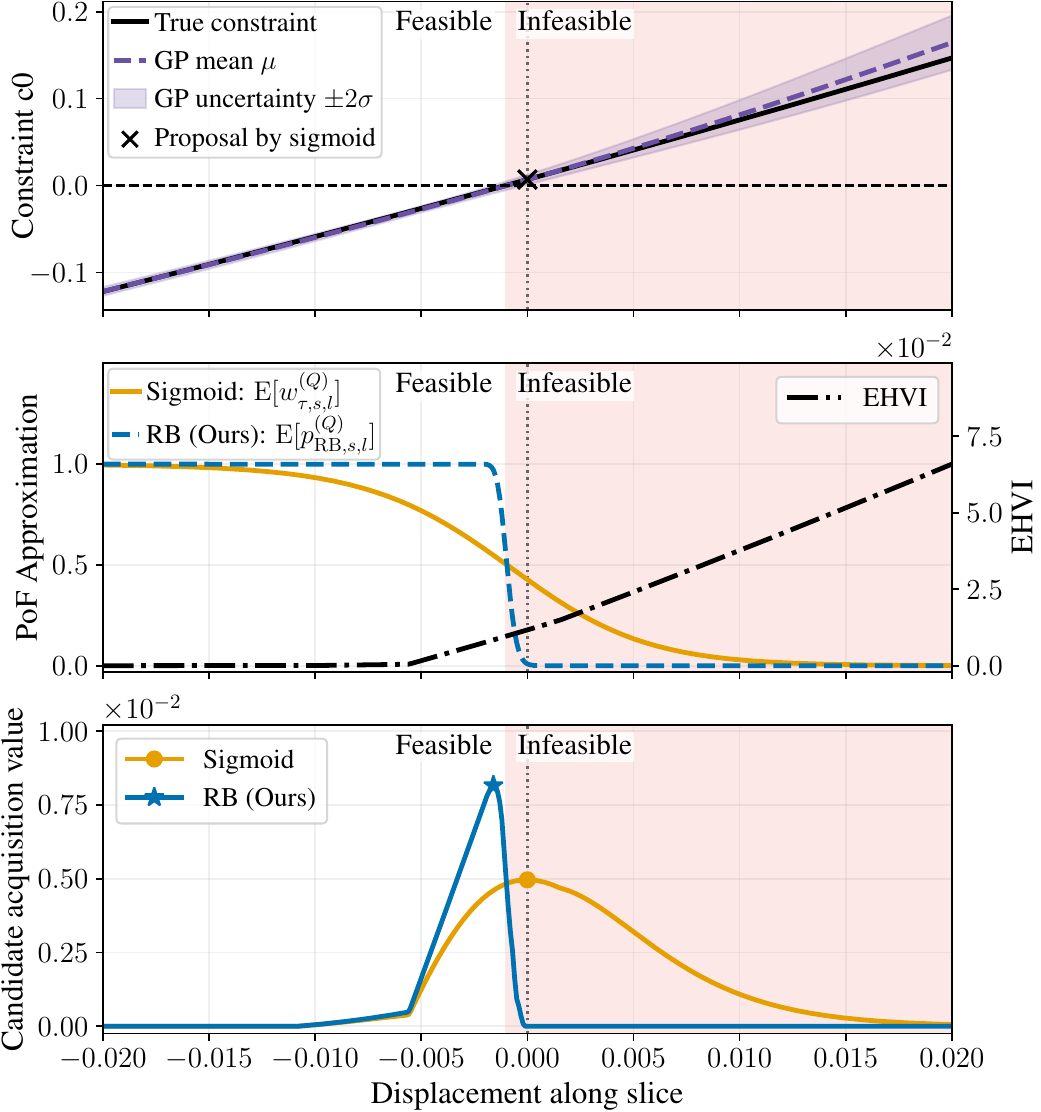}
  \end{minipage}
  \hspace*{1mm}
  \begin{minipage}[t]{0.480\linewidth}
    \vspace{-3.7mm}
    \caption{
      AF comparison with $Q=16$ between the \textcolor{BabaBlue}{RB} and \textcolor{BabaOrange}{sigmoid} approaches on TNK \citep{tanaka1995ga}.
      The slice is defined by connecting the maxima for each approach ($\textcolor{BabaBlue}{\bigstar}$: RB,  \textcolor{BabaOrange}{\raisebox{-0.15em}{\scalebox{1.5}{$\bullet$}}}: sigmoid).
      \textbf{Top}: The true constraint (black solid) and \textcolor{GPPurple}{its estimation by a GP} (purple shade: $\pm 2\sigma$).
      The feasibility boundary starts when the true constraint crosses the constraint threshold line (black dashed).
      \textbf{Middle}: Expected PoF approximations by \textcolor{BabaOrange}{a sigmoid $\smashsmall{\mathbb{E}[w^{(Q)}_{\tau,s,l}]}$} and \textcolor{BabaBlue}{RB \smashsmall{$\mathbb{E}[p_{\mathrm{RB},s,l}^{(Q)}]$}}, with EHVI shown on the right axis.
      The approximation by a sigmoid remains positive well beyond the feasibility boundary, whereas that by RB is nearly zero. 
      EHVI (black solid) increases towards the infeasible region.
      \textbf{Bottom}: AF values along the slice (\textcolor{BabaOrange}{sigmoid}, \textcolor{BabaBlue}{RB}).
      The sigmoid approach peaks in the infeasible region, driven by the higher EHVI there.
      By contrast, the RB approach peaks in the near-boundary feasible region with nearly zero AF in the infeasible region.
    }
    \label{fig:tnk-acqf-q4}  
  \end{minipage}

  \vspace{-3mm}
\end{figure}

As discussed earlier, our method uses an unbiased PoF estimator, while the sigmoid approach does not.
This implies that the sigmoid approach can overestimate the promise of candidates, even if the GP confidently predicts infeasibility.
Let \smash{$\mu_{l,s}$} and \smash{$\sigma_{l,s}$} denote the conditional mean and standard deviation of \smashsmall{$g_l^{(Q)}$} given $Z_s$.
\begin{proposition}[Sigmoid Bias: Sigmoid Does Not Vanish for Highly Confident Infeasibility]
  \label{prop:method-sigmoid-smoothing-bias}
  Fix $\tau > 0$ and the means $\mu_{l,s}$, with $\mu_{k,s} > 0$ for some $k$.
  As $\sigma_{l,s} \to 0^+$ for all $l$, we have

  \vspace{-6mm}
  \begin{equation}
      \pcondsbody
      = \Prob[\vecgQ \preceq \veczero_L \mid Z_s]
      \rightarrow 0,\,
      w^{(Q)}_{\tau,s}
      \stackrel{P}{\rightarrow} \prod_{l=1}^{L} \varsigma\left(-\frac{\mu_{l,s}}{\tau}\right) > 0,
    \label{eq:method-sigmoid-smoothing-limit}
  \end{equation}

  \vspace{-4.5mm}\noindent
  where \smash{$\stackrel{P}{\rightarrow}$} denotes convergence in probability.
\end{proposition}

\vspace{-4mm}
\begin{proofsketch}
  We have \smashsmall{$0 \leq \pcondsbody \leq \Prob[g_k^{(Q)} \leq 0 \mid Z_s] = \Phi(-\mu_{k,s}/\sigma_{k,s}) \rightarrow 0$}, where $\Phi$ is the standard normal cumulative distribution function.
  As \smashsmall{$\sigma_{l,s} \to 0^+$} for all $l$, the samples \smashsmall{$\tilde{g}^{(Q)}_{s,l}$} converge jointly in probability to $\mu_{l,s}$, so continuity and positivity of the sigmoid give the second limit.
\end{proofsketch}

\vspace{-4mm}
Thus, when \smashsmall{$\HVIQ_s > 0$} for some $s$, \smashsmall{$\alphahatrbS = \frac{1}{S}\sum_{s=1}^{S}\HVIQ_s \pcondsbody \to 0$}, whereas the sigmoid estimator \smashsmall{$\alphahatsigS \coloneqq \frac{1}{S}\sum_{s=1}^{S}\HVIQ_s w^{(Q)}_{\tau,s}$} remains positive.
Informally, a sufficiently large HVI can remain attractive under the sigmoid approach even when the GP confidently predicts a constraint violation, whereas our approach discards such points.

\vspace{-2mm}
\Cref{fig:tnk-acqf-q4} intuitively illustrates this behavior.
In this problem setup, EHVI grows towards the infeasible region, necessitating accurate feasibility awareness.
Indeed, this problem setup exemplifies a widely recognized problem class where constrained optima lie near feasibility boundaries~\citep{picheny2014stepwise,liu2022handling,tian2024boundary}.
In general, observing constraint violations reduces $\sigma_{l,s}$ near the evaluated points while establishing $\mu_{l,s} > 0$.
\Cref{fig:tnk-acqf-q4} (\textbf{Top}) visualizes this phenomenon, enabling \smashsmall{$\pcondbody$} to approximate the boundary accurately.
The GP correctly predicts $\mu_{l,s}>0$ in the infeasible region with the thin standard deviation band, i.e., \smash{$\sigma_{l,s} \simeq 0^+$}.
\Cref{eq:method-sigmoid-smoothing-limit} enforces \smashsmall{$\alphahatrbS \to 0$} in the infeasible region under this scenario.
Therefore, the RB approach sharply drops at the feasibility boundary in \Cref{fig:tnk-acqf-q4} (\textbf{Bottom}).
Interestingly, this behavior can be explained by strong repulsive gradients against highly confident infeasibility as discussed in \Cref{rem:log-pcond-vs-sigmoid}.
In contrast, the AF of the sigmoid approach remains positive and incorrectly attains its optimum in the infeasible region, meaning the GP's infeasibility confidence is not fully reflected in the AF.
Infeasible candidates with large HVI become attractive with this positive residual, leading to repeated infeasible evaluations even after the GP has fully accounted for the feasibility boundaries.
Although \smashsmall{$\tau \to 0^+$} mitigates the issue, the sigmoid relaxation approaches the hard indicator \smashsmall{$\indQ$}, so the increasingly sharp transition makes the AF optimization harder while still requiring parameter tuning.

\vspace{-3mm}
\subsection{Practical Considerations}
\label{sec:practical}
\vspace{-2mm}

Our implementation follows sequential greedy and independent GPs due to the practical advantages discussed in \Cref{sec:background}.
\eqref{eq:method-rb-estimator} then becomes the following closed form:

\vspace{-6mm}
\begin{equation}
  \alphahatrbS
  = \frac{1}{S} \sum_{s=1}^{S} \HVIQ_s \prod_{l=1}^{L} \Phi(-\mu_{l,s} / \sigma_{l,s}),
\end{equation}

\vspace{-3mm}\noindent
where \smash{$\mu_{l,s}$} and \smash{$\sigma_{l,s}$} are the conditional moments in \Cref{sec:sigmoid-vs-rb}.
The sigmoid approach instead computes \smashsmall{$\varsigma(-\tilde{g}^{(Q)}_{s,l}/\tau)$} using a fantasy sample from the same moments.
Since the two estimators share the GP posterior and the Cholesky factors, both require $O(SL)$, and the inference cost difference comes solely from evaluating $\Phi$ versus $\varsigma$.
We report mean and cumulative proposal times in \Cref{fig:runtime-workers,fig:runtime-histories}, and per-call AF times in \Cref{fig:acqf-call-runtime}.
Recall that \Cref{thm:method-conditional-feasibility-exactness} uses neither assumption, so exactness, variance reduction, and differentiability are preserved even if either is dropped.
Dropping independence turns \smashsmall{$\pcondbody$} into an $L$-dimensional Gaussian CDF, and dropping sequential greedy makes the exact AF enumerate $2^{Q}-1$ batch subsets where RB weights each term by the conditional probability that all its points are feasible (\Cref{rem:role-of-three-assumptions}).
Our small-scale test of RB with a multi-output GP showed no clear benefit over independent GPs (\Cref{fig:mogp} in \Cref{sec:additional-experiments}).

\begin{figure}[t]
  \centering
  \hspace*{-2mm}\includegraphics[width=1.02\linewidth]{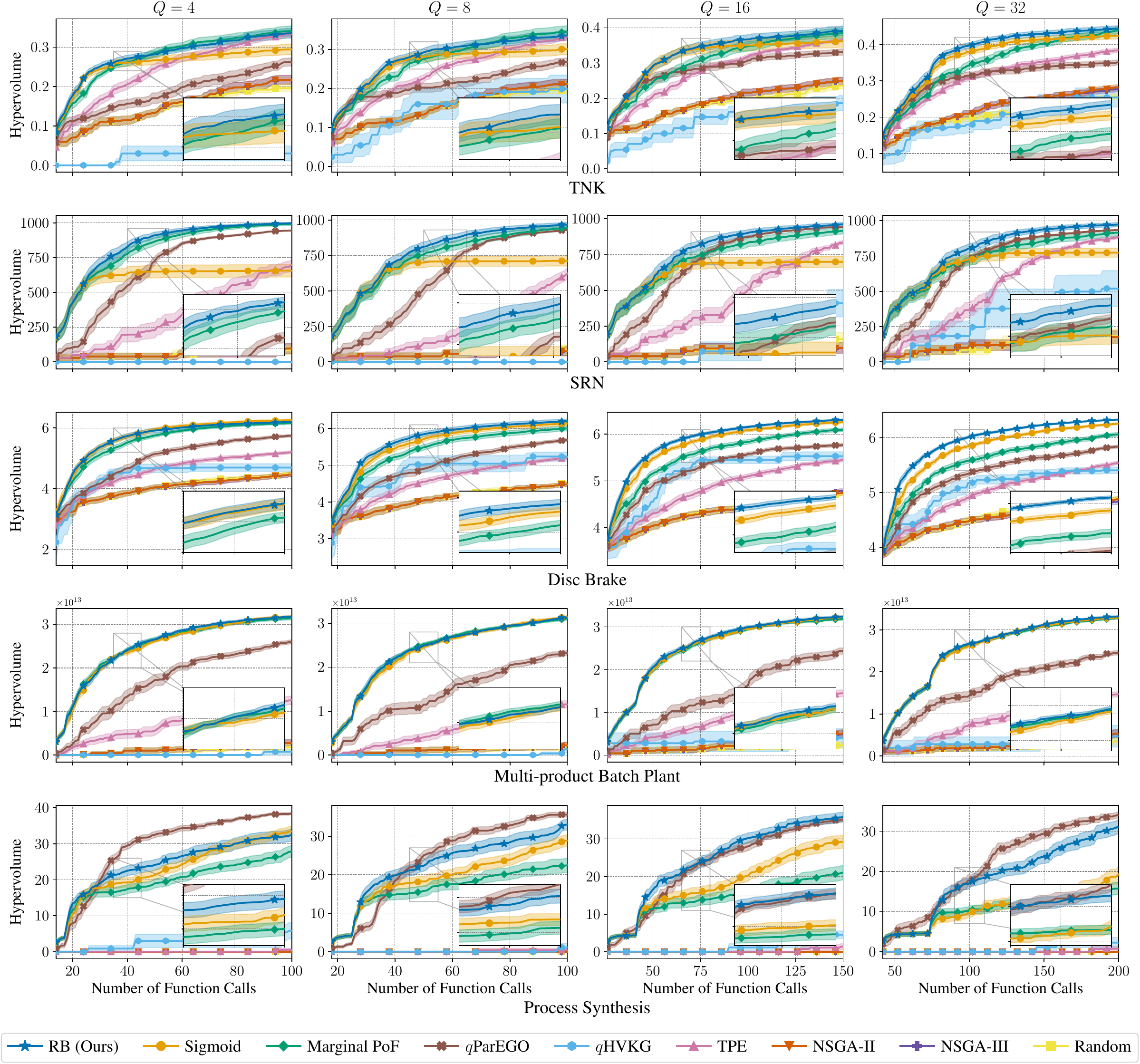}

  \vspace{-3mm}
  \caption{
    Hypervolume of the feasible observations found versus the number of completed function evaluations (higher is better).
    Rows show TNK, SRN, Disc Brake, Multi-product Batch Plant, and Process Synthesis; columns correspond to the batch size of $Q\in\{4,8,16,32\}$.
    Lines and shaded bands denote the mean and the standard error, respectively, both computed over $30$ independent runs with different random seeds
    except for $q$HVKG, which used $5$ seeds owing to its computational cost.
    Insets magnify early-stage differences.
    \textcolor{BabaBlue}{RB} ($\textcolor{BabaBlue}{\bigstar}$) achieves high hypervolume stably even at large $Q$.
  }
  \label{fig:hv-workers}

  \vspace{-5mm}
\end{figure}

\vspace{-2mm}
\section{Experiments}
\label{sec:experiments}
\vspace{-2mm}

Finally, we benchmark our method against widely used baselines on both synthetic and real-world design configuration problems.
Since $q$LogCEHVI, adopted by tools such as Ax~\citep{olson2025ax} and Optuna, is already the standard for CMO, the goal of this experiment is not to demonstrate the superiority of the RB approach over other state-of-the-art methods.
Rather, our aim is to justify replacing the sigmoid approach with the tuning-free RB approach.
To this end, our evaluation focuses on whether the RB approach is stable and whether its performance is indistinguishable from or superior to the marginal PoF and sigmoid approaches.
At $Q=1$, the exact analytic LogCEHVI is available, so all three use it for the first candidate in each batch and, given a fixed random seed and an identical search history, select the same candidate.

\vspace{-2mm}
\subsection{Experimental Setup}
\vspace{-2mm}
\paragraph{Baseline Methods.}
Since Optuna~\citep{akiba2019optuna} is widely used in practice for black-box optimization, we chose official methods that support CMO in this package and in Optuna Integration:
(1) random search~\citep{bergstra2012random},
(2) NSGA-II~\citep{deb2002fast},
(3) NSGA-III~\citep{deb2013evolutionary,jain2013evolutionary},
(4) TPE~\citep{ozaki2020multiobjective,watanabe2026optuna},
(5) $q$ParEGO~\citep{knowles2006parego,daulton2020differentiable}, and
(6) $q$HVKG~\citep{daulton2023hypervolume}, where the last two are provided by \texttt{BoTorchSampler}.
In addition, we also compare our method against $\alphacand$ with the sigmoid relaxation and against $\alphacand$ with the marginal PoF discussed in \Cref{sec:motivating-marginalization}.
Notice that our GP-based BO implementations follow Optuna, which uses $q$LogCEHVI with $\tau{=}10^{-2}$.
This means that our pipeline utilizes sequential greedy and independent GPs, which are recommended in practice, as discussed in \Cref{sec:background}.
See \Cref{appx:experimental-setup} for more details.

\vspace{-2mm}
\paragraph{Benchmark Problems.}
For synthetic functions, we selected TNK~\citep{tanaka1995ga} and SRN~\citep{srinivas1994muiltiobjective,garrido2020parallel}.
TNK is a non-linear bi-objective ($M{=}2$) benchmark instance with two non-linear inequality constraints ($L{=}2$) featuring multiple disconnected Pareto fronts over a two-dimensional continuous search space ($d{=}2$) with the feasible fraction $p_{\mathrm{feas}}{\simeq} 5\%$, which is estimated by Monte-Carlo sampling with the sample size of $10^6$.
SRN is characterized by its small feasible fraction ($M{=}2,L{=}2,d{=}2,p_{\mathrm{feas}}{\simeq} 0.2\%$).
Efficient search on these problems requires accurate infeasibility awareness.

For real-world problems, we used Process Synthesis ($M{=}2,L{=}9,d{=}7,p_{\mathrm{feas}}{<}10^{-4}\%$)~\citep{kocis1989modelling}, Disc Brake ($M{=}2,L{=}4,d{=}4,p_{\mathrm{feas}}{\simeq} 64\%$)~\citep{ray2002swarm}, and Multi-product Batch Plant ($M{=}3,L{=}10,d{=}10,p_{\mathrm{feas}}{\simeq} 0.6\%$)~\citep{dhiman2018multi}.
Process Synthesis aims to optimize the structural layout and operating conditions of a chemical process to minimize deviations from ideal performance targets over a mixed search space with three continuous variables for physical operations and four binary variables for flowsheet configuration.
Disc Brake seeks to optimize an automotive disc brake by minimizing its weight and braking time.
The design relies on four continuous variables like disc dimensions and engaging force, constrained by thickness, pressure, and temperature.
Multi-product Batch Plant focuses on designing a chemical plant that produces multiple products while minimizing costs and overall production time.
To simulate asynchronous optimization, we followed the scheme proposed by \citet{watanabe2024fast} for correctness.

As the primary interest of constrained optimization is whether optimization is efficient even under strict constraints, we chose problems with tight constraints that vary along these axes: a small feasible fraction ($p_{\mathrm{feas}}{\lesssim}0.6\%$ for SRN, Process Synthesis, and Multi-product Batch Plant), disconnected feasible regions (TNK), and many constraints ($L{\ge}9$ for Process Synthesis and Multi-product Batch Plant).
Disc Brake ($p_{\mathrm{feas}}{\simeq}64\%$) serves as a contrast with a large feasible fraction.
We included problems with different numbers of objectives ($M{=}2,3$) and search space types (Process Synthesis and Multi-product Batch Plant have mixed search spaces).
TNK also verifies the marginal-PoF bias visualized in \Cref{fig:tnk-q16-pof-landscape} through its performance gap between marginal PoF and RB at large $Q$.
\Cref{fig:high-dim-results} in \Cref{sec:additional-experiments} further provides the results on high-dimensional problems.

\vspace{-2mm}
\subsection{Results and Discussion}
\vspace{-2mm}

\begin{figure}[t]
  \noindent
  \begin{minipage}[t]{0.49\linewidth}
    \vspace{0pt}
    \centering
    \includegraphics[width=\linewidth]{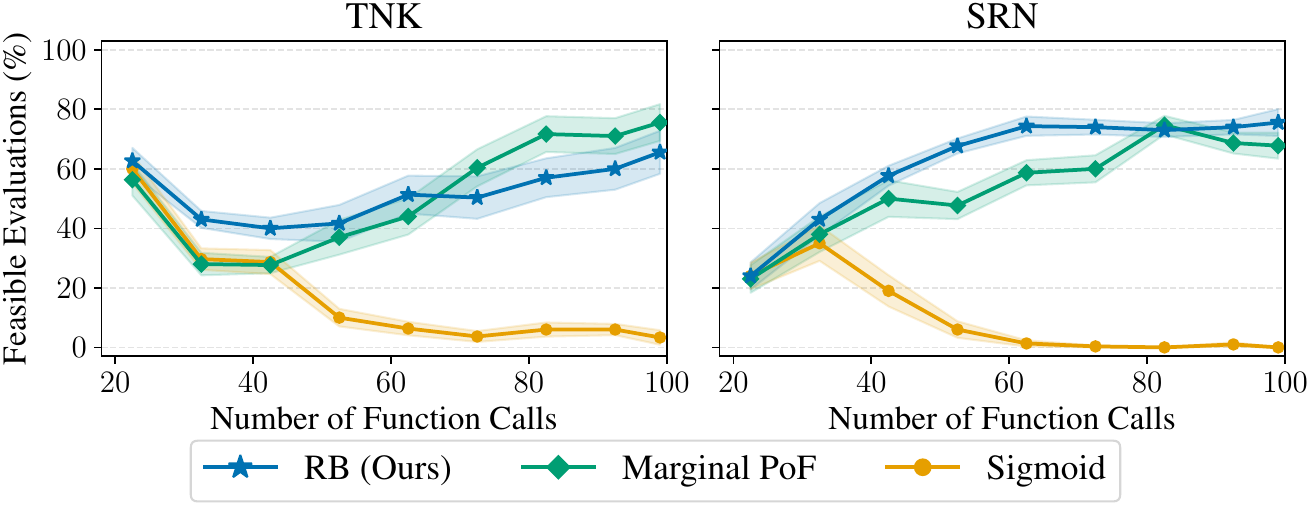}

    \vspace{-3mm}
    \setcounter{figure}{4}
    \caption{
      Feasible ratio on TNK and SRN with $Q{=}8$.
      Ratios are computed over a rolling window of the $10$ most recent evaluations.
      Lines and shaded bands denote the mean and the standard error, respectively, both computed over $30$ independent runs with different random seeds.
      The sigmoid approach's ratio declines, validating \Cref{sec:sigmoid-vs-rb}'s discussion.
    }
    \label{fig:feasible-rate}

    \vspace{2mm}
    \includegraphics[width=\linewidth]{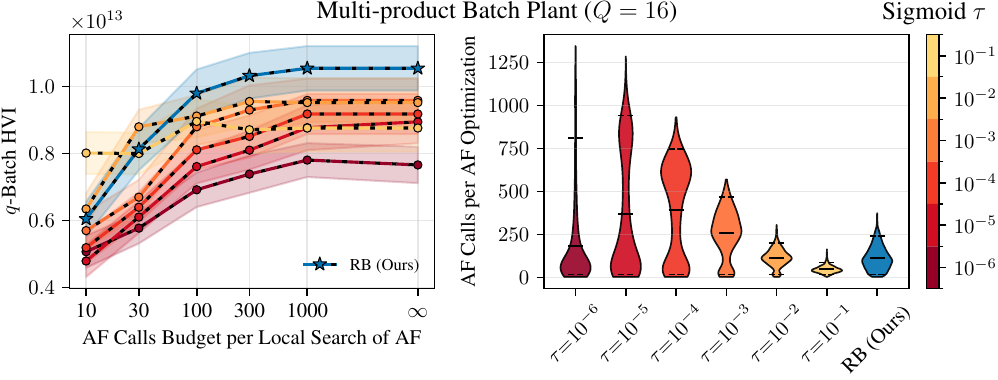}
    \setcounter{figure}{5}
    \vspace{-8mm}
    \caption{
      AF optimization stability analysis of small $\tau$ on Multi-product Batch Plant with $Q{=}16$.
      Each experiment was performed over $30$ independent runs with different random seeds.
      \textbf{Left}: $q$-batch HVI against completed observations for varied AF optimization budget.
      Large $\tau$ is more robust to a smaller budget, while small $\tau$ requires more budget.
      \textbf{Right}: AF calls needed for convergence per local search.
      Small $\tau$ needs more AF calls for convergence.
    }
    \label{fig:small-tau-effects}
  \end{minipage}
  \hfill
  \begin{minipage}[t]{0.49\linewidth}
    \vspace{0pt}
    \centering
    \includegraphics[width=\linewidth]{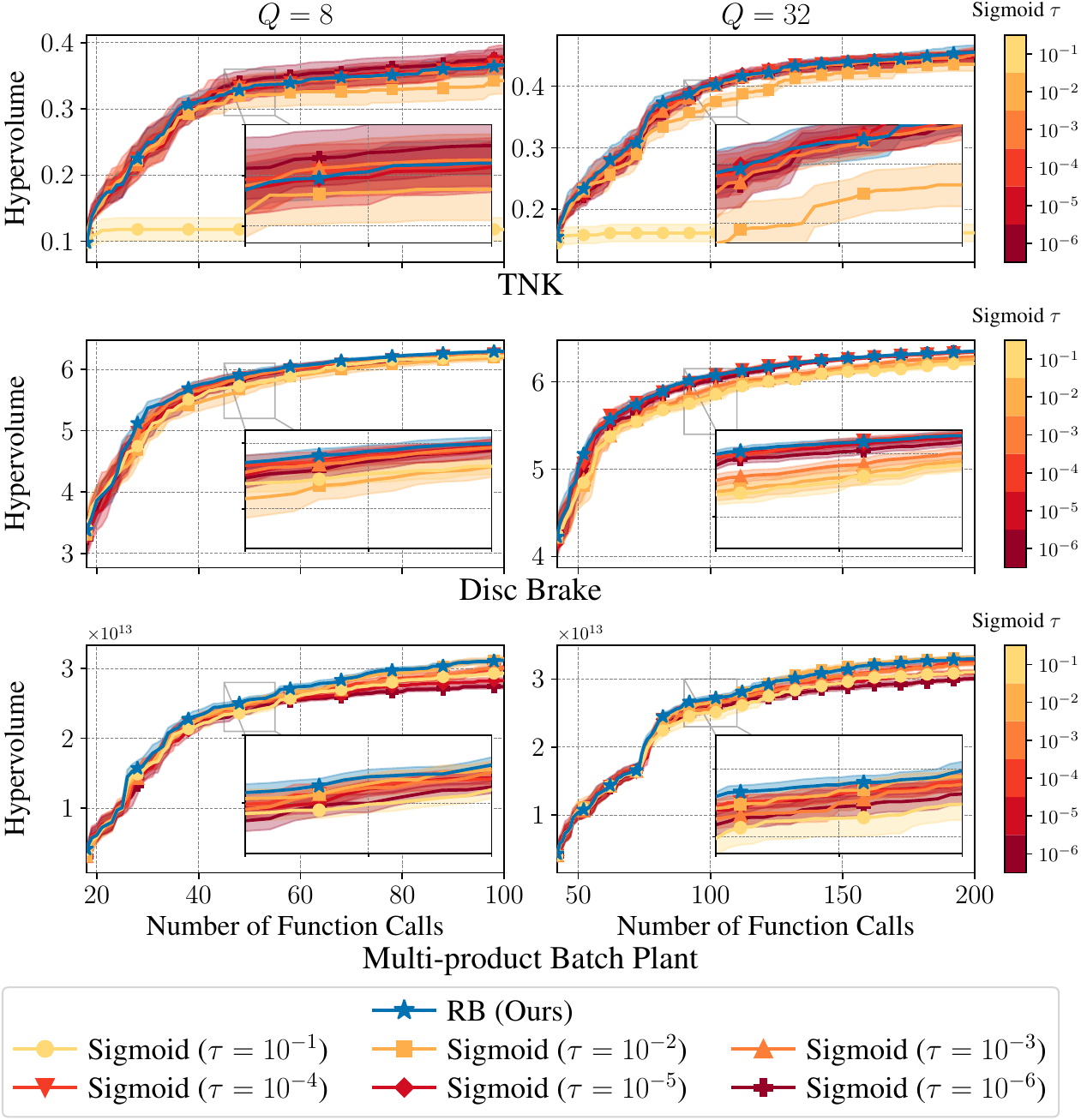}

    \setcounter{figure}{6}
    \caption{
      Sensitivity of the sigmoid approach to $\tau\in\{10^{-1},10^{-2},\ldots,10^{-6}\}$, compared with RB, which requires no $\tau$.
      Rows show TNK, Disc Brake, and Multi-product Batch Plant; columns correspond to $Q\in\{8,32\}$.
      Lines and shaded bands denote the mean and the standard error, respectively, both computed over $10$ independent runs with different random seeds.
      Multi-product Batch Plant (\textbf{Bottom}) yielded worse performance with small $\tau$, especially in the late stage, whereas TNK (\textbf{Top}) and Disc Brake (\textbf{Middle}) underperformed with large $\tau$.
      This shows the practical advantage of not requiring tuning.
    }
    \label{fig:tau-results}
  \end{minipage}

  \vspace{-3mm}
\end{figure}

\paragraph{Does the Proposed Method Achieve Stable Performance?}
\Cref{fig:hv-workers} plots the feasible HV history for these problems.
For TNK, Process Synthesis, and Disc Brake, performance of marginal PoF and RB diverges as $Q$ grows.
In fact, some marginal PoF runs failed for large $Q$ due to numerical instability of the Cholesky decomposition induced by concentrated suggestions.
The results on SRN and Process Synthesis clearly demonstrate the failure of the sigmoid approaches.
Despite these results, the three methods including ours share an identical pipeline at $Q = 1$, leading to indistinguishable performance as observed in Multi-product Batch Plant.
Since we aim for a tuning-free yet stable method, these results are expected.
On the other hand, our method outperformed the other BO baselines, except for $q$ParEGO on Process Synthesis, confirming that the stabilization pays off in practice.

\paragraph{How Does the Sigmoid Bias Affect Optimization?}
\Cref{fig:feasible-rate} illustrates prolonged HV stagnation of the sigmoid approach after the early stage on TNK and SRN.
The feasible ratio of the sigmoid approach gradually declines toward zero thereafter, whereas RB and marginal PoF recover.
Repeated violations make GP increasingly confident about infeasibility predictions.
Nevertheless, the sigmoid relaxation retains a positive PoF, so candidates with a large HVI can remain attractive despite these predictions.
This is consistent with \Cref{prop:method-sigmoid-smoothing-bias} and \Cref{sec:sigmoid-vs-rb}.

\paragraph{Is Small $\tau$ Stable?}
\Cref{fig:small-tau-effects} visualizes AF call counts and the obtained $q$-batch HVI, capped by a maximum AF call budget during the local search.
Note that an infinite budget was consistently used in the other experiments to observe the true performance of small $\tau$.
For fairness, we collected \smashsmall{$\calD_{N}$} ($N{=}200$) using TPE for all setups.
\Cref{fig:small-tau-effects} (\textbf{Right}) shows that small $\tau$ needs more iterations to converge, resulting in poorer performance for small $\tau$ in \Cref{fig:small-tau-effects} (\textbf{Left}) when setting a smaller budget.
Note that since gradient-based optimization with \smashsmall{$\tau{=}10^{-6}$} did not work well with a poor starting point, some runs ended up stuck at that point, explaining the peak at the small AF calls.

\begin{figure}[t]
  \centering
  \includegraphics[width=\linewidth]{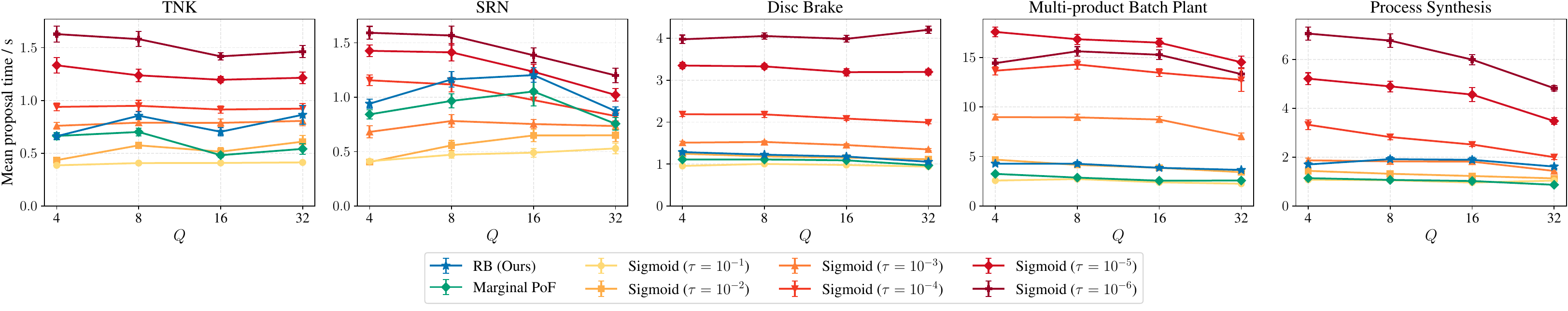}

  \vspace{-3mm}
  \caption{
    Mean wall-clock proposal time for RB, marginal PoF, and the sigmoid approach with different temperatures.
    We averaged the time to propose a single point, including both GP fitting and AF optimization from the end of random initialization to $100$ completed evaluations, for every $Q$.
    Error bars indicate standard errors over $10$ random seeds.
    As illustrated in \Cref{fig:small-tau-effects}, small $\tau$ can make AF gradients unstable and increase the number of AF calls needed for convergence, resulting in longer proposal times.
    \Cref{fig:acqf-call-runtime} reports the wall-clock time per AF call, which differs little between RB and the sigmoid approach.
  }
  \label{fig:runtime-workers}
\end{figure}

\Cref{fig:runtime-workers} further quantifies the computational cost of the optimization instability in \Cref{fig:small-tau-effects}.
Small $\tau$ increases the sigmoid approach's wall-clock proposal time, as unstable gradients require more AF calls for convergence.
RB's stable gradients avoid this temperature-dependent increase.
Indeed, the time per AF call is similar for RB and the sigmoid approach (\Cref{fig:acqf-call-runtime} in \Cref{sec:additional-experiments}), consistent with \Cref{sec:practical}.
Although the sigmoid approach with large $\tau$ is faster than RB on TNK and SRN, this apparent speedup comes with repeated proposals of similar infeasible points (\Cref{fig:feasible-rate}) and HV stagnation (\Cref{fig:hv-workers}).
Cumulative proposal times are shown in \Cref{fig:runtime-histories} (\Cref{sec:additional-experiments}).
These results highlight the importance of RB's stable gradients.

\paragraph{Does $\tau$ Need to Be Tuned?}
\Cref{fig:tau-results} shows the sensitivity of the sigmoid approach to $\tau$.
The result on TNK shows that a large $\tau$ can significantly underperform, making small $\tau$ promising.
By contrast, the result on Multi-product Batch Plant provides the scenario where small \smashsmall{$\tau\in \{10^{-3}, \dots, 10^{-6}\}$} performs significantly worse than RB ($p < 0.05$ by the Wilcoxon signed-rank test).
Theoretically speaking, \smashsmall{$\Ex[\alphahatsigS] \to \Ex[\alphahatrbS]$} (\smashsmall{$\tau \to 0^+$}) from \Cref{thm:method-conditional-feasibility-exactness}, so the performance should be similar for small $\tau$.
However, it is challenging to achieve this due to unstable gradients.
Given the tradeoff, $\tau$ needs to be tuned, making our tuning-free choice appealing.

\vspace{-2mm}
\section{Conclusion}
\vspace{-2mm}

This paper discussed the pitfalls of eliminating the sigmoid function from $q$CEHVI.
Our empirical and theoretical analyses explained the downsides of the sigmoid and na\"ive marginalization, and showed our approach resolves these issues.
Experiments demonstrated our method performs stably and confirmed our empirical findings generalize to real-world problems, justifying the RB approach.

\newpage

\subsection*{AI Use Statement}

In this work, we used generative AI tools to
  assist in the writing of proofs,
  formulate mathematical claims, and
  assist with translation.
We have not used generative AI tools to
  help develop theoretical models or conceptual frameworks,
  provide critical ingredients for proving mathematical claims,
  propose or refine hypotheses,
  design or provide feedback on research  methodology or experiments,
  implement methods,
  clean and reformat dataset,
  support qualitative and thematic data analysis, and
  interpret results.
Also,
  generating synthetic data sets
are not applicable to this work.
Additionally, we used generative AI tools to
%
  improve readability,
  create or edit software code (documentation and minor refactoring).
We have reviewed all AI-assisted work.
  All AI-assisted text, code, and documentation, including English-language editing and translation, were thoroughly reviewed by the authors. The authors verified their correctness and appropriateness and substantially revised them as needed before incorporating them into the final work.
We take responsibility for the final content of this work, including text, claims or artifacts produced with the aid of generative AI.

\subsection*{Ethics Statement}

This section is not applicable to this work.

\subsection*{Reproducibility Statement}

We list the references for each source:
\begin{enumerate}
    \ificlrfinal
      \item Implementation: See \url{https://github.com/kaito47802/bo-qcehvi-dev}.
    \else
      \item Implementation: See ``Supplementary Material''. The implementation will be publicly available after acceptance.
    \fi
    \item Theoretical Assumptions: \Cref{sec:assumptions} for all results and \Cref{app:seq-greedy} for the results specifically under the sequential greedy and independent GPs.
    \item Theoretical Results: \Cref{app:theories}.
    \item Benchmark Problems: \url{https://hub.optuna.org/benchmarks/}.
    \item Data Preprocessing: Followed \texttt{GPSampler} in \href{https://github.com/optuna/optuna/blob/v5.0.0/optuna/samplers/_gp/sampler.py}{Optuna 5.0}. See our implementation above as well.
\end{enumerate}

\bibliography{refs}
\bibliographystyle{iclr2027_conference}

\appendix

\crefalias{section}{appendix}
\crefalias{subsection}{appendix}
\crefalias{subsubsection}{appendix}

\section{Theory}
\label{app:theories}

Throughout, every probability, expectation, variance and covariance is w.r.t.\ the GP posterior given the history $\calD_N$.
Namely, we suppress the conditioning $\sigma(\calD_N)$, where $\sigma(\cdot)$ is the $\sigma$-algebra generated by a map, unless it matters.
Every statement is quantified over a batch \smashsmall{$\vecx^{(1:Q)} \coloneqq (\vecx^{(1)}, \dots, \vecxQ) \in \calX^Q$}, of which \smashsmall{$\vecx^{(\calR)}$} is the running trials and \smashsmall{$\vecx^{([Q] \setminus \calR)}$} are the candidate points, where $\calR \coloneqq [\qrun] $ for some $\qrun \in \{0\} \cup [Q - 1]$ is the running trial index set and $\calR = \emptyset$ for $\qrun = 0$.
The shuffle of $\calR$ does not change any result below, so this canonical prefix is taken without loss of generality.
The arguments are displayed only where they matter.
Subset indices of $[Q]$ are written $\calI$, and $\calI_1, \calI_2$ where two of them occur in the same display.
The appendix is stated in terms of the \emph{feasible observations} $\Yfeas \coloneqq \{\vecy_n \in Y_N \mid \vecc_n \preceq \veczero_L\}$.
Note that every variance and MSE statement is stated for $S$ iid draws, and none of them covers the QMC draws.

\subsection{Assumptions \& Definitions}
\label{sec:assumptions}
The following assumptions are used throughout the appendix.

\begin{assumption}
\label{as:kernel}
The joint prior over the $M + L$ latent outputs $(f_1, \dots, f_M, g_1, \dots, g_L)$ is a GP whose matrix-valued kernel $k$ is continuously differentiable in its input arguments and strictly positive definite, and the observation noise variance satisfies $\varn > 0$.
\end{assumption}

\begin{assumption}
\label{as:finite-ref}
The reference point $\vecr \in \mathbb{R}^M$ is finite, and $\Yfeas$ is a finite subset of $\calY \coloneqq (-\infty, \vecr)$.
\end{assumption}

For notational simplicity, we use the following definitions.

\begin{definition}[Hypervolume Improvement]
\label{def:improvement-regions}
Let the \smash{$\calHf$}-measurable \emph{hypervolume improvement} of the batch points indexed by any $\calI \subseteq [Q]$ be
\begin{align}
    \hvi^{(\calI)} &\coloneqq \vol\Bigl(\textstyle\bigcap_{q \in \calI} \bigl[\vecf^{(q)}, \vecr\bigr) \setminus \textstyle\bigcup_{\vecy \in \Yfeas} [\vecy, \vecr)\Bigr) \ \ge 0 ,
    \label{eq:V-S}
\end{align}
\end{definition}

For $\calI \neq \emptyset$ and any $q \in \calI$, \eqref{eq:V-S} bounds \smash{$0 \le \hvi^{(\calI)} \le \prod_{m=1}^{M} \relu(r_m - f_m^{(q)})$}, and \eqref{eq:delta-Q}-\eqref{eq:const-C} below bound \smashsmall{$\Dq{Q}$} by the same expression at $q = Q$ and $B$ by the sum of those expressions over $q \in [Q-1]$.
Each factor is finite by \Cref{as:finite-ref} and has moments of every order under the Gaussian posterior, so generalized H\"older's inequality places \smashsmall{$\hvi^{(\calI)}$}, \smashsmall{$\Dq{Q}$}, \smashsmall{$B \in L^p$} for every $p \ge 1$, and every expectation, variance and covariance in this appendix is finite.

\begin{definition}[The Rao-Blackwell Conditioning Lattice]
\label{def:sigma-algebras}
Define
\begin{equation}
    \calHf \coloneqq \sigma\bigl(\vecf^{(1:Q)}\bigr), \qquad
    \calHR \coloneqq \sigma\bigl(\vecf^{(1:Q)}, \vecg^{(\calR)}\bigr), \qquad
    \calHg \coloneqq \sigma\bigl(\vecg^{(1:Q-1)}\bigr) .
    \label{eq:sigma-algebras}
\end{equation}
The \emph{Rao-Blackwell conditioning lattice} is the family of $\sigma$-algebras $\calH$ with \smashsmall{$\calHf \subseteq \calH \subseteq \calHz$}.
Its top \smashsmall{$\calHz$} is everything that is sampled except the candidate constraint values \smashsmall{$\vecgQ$}.
Its bottom \smashsmall{$\calHf$} retains the objective fantasy samples alone and marginalizes every constraint latent.
\end{definition}

For nested $\calH_1 \subseteq \calH_2$, an integrable $X_1$ and a $\calH_1$-measurable $X_2$ with $X_1 X_2$ integrable, we use the tower property $\Ex[\Ex[X_1 \mid \calH_2] \mid \calH_1] = \Ex[X_1 \mid \calH_1]$ and the pull-out property $\Ex[X_1 X_2 \mid \calH_1] = X_2 \Ex[X_1 \mid \calH_1]$ throughout, both a.s.

\begin{definition}[Fantasy Pareto Set \& Candidate Hypervolume Improvement \& Baseline]
\label{def:fantasy-front}
\begin{align}
    \Yfeas^{(1:q)} &\coloneqq \Yfeas \cup \bigl\{ \vecf^{(q^\prime)}
    ~\big|~ \vecg^{(q^\prime)} \preceq \veczero_L,\ q^\prime \in [q] \bigr\},
    \label{eq:feasible-fantasy-front} \\
    \Dq{Q} &\coloneqq \HVIQ = V\bigl(\Yfeas^{(1:Q-1)} \cup \{\vecfQ\}, \vecr\bigr)
    - V\bigl(\Yfeas^{(1:Q-1)}, \vecr\bigr) \ \ge 0, \label{eq:delta-Q} \\
    B &\coloneqq V\bigl(\Yfeas^{(1:Q-1)}, \vecr\bigr)
    - V(\Yfeas, \vecr) \ \ge 0 . \label{eq:const-C}
\end{align}
Both are $\calHz$-measurable, and we write $\Yfeass^{(1:Q-1)}, \Dq{Q}_s, B_s$ for the $s$-th fantasy sample.
\end{definition}

Define \smashsmall{$\Ind^{(\calI)} \coloneqq \prod_{q \in \calI} \Ind\bigl[\vecg^{(q)} \preceq \veczero_L\bigr]$} so that \smashsmall{$\Ind^{(\calI_1)} \Ind^{(\calI_2)} = \Ind^{(\calI_1 \cup \calI_2)}$} for disjoint $\calI_1, \calI_2$.
The conditional PoF is written as \smashsmall{$\pS{\calI}{\calH} \coloneqq \Prob[\Ind^{(\calI)} \mid \calH]$} given a lattice member \smashsmall{$\calH$}.
Write \smashsmall{$\pfeas{\calH} \coloneqq \pS{\{Q\}}{\calH}$} and \smashsmall{$\indQ \coloneqq \Ind^{(\{Q\})}$} for the singleton case.
At \smashsmall{$\calHf$}, \smashsmall{$\calHz$} and \smashsmall{$\calHg$}, the conditional law of the remaining fantasy samples is Gaussian, and \smashsmall{$\pS{\calI}{\calH}$} denotes that given by its $|\calI| L$-dimensional Gaussian CDF.

\begin{lemma}[Hard Indicator Utility $\uhard$]
\label{lem:pathwise-telescoping}
For every $\vecx^{(1:Q)} \in \calX^Q$ and pathwise,
\begin{equation}
V(\Yfeas^{(1:Q)}, \vecr) - V(\Yfeas, \vecr) = \sum_{\emptyset \neq \calI \subseteq [Q]} (-1)^{|\calI|+1} \hvi^{(\calI)} \Ind^{(\calI)} = B + \Dq{Q} \indQ = \uhard.
\label{eq:multilinear-expansion}
\end{equation}
\end{lemma}

\begin{proof}
Let \smash{$R \coloneqq \bigcup_{\vecy \in \Yfeas} [\vecy, \vecr)$} be the region dominated by the feasible observations and let
\begin{equation}
    A_q \coloneqq \bigl[\vecf^{(q)}, \vecr\bigr) \setminus R \, (q \in [Q]),
    \, \text{so that} \,
    \vol\Bigl(\textstyle\bigcap_{q \in \calI} A_q\Bigr) = \hvi^{(\calI)}
    \, \text{for}\, \calI \neq \emptyset
    \label{eq:A-q}
\end{equation}
by \eqref{eq:V-S}, every such volume being finite because $\vecr$ is finite.
Let \smashsmall{$\calI_\Omega \coloneqq \{q \in [Q] \mid \vecg^{(q)} \preceq \veczero_L\}$} be the realized feasible index set, for which \smashsmall{$\Yfeas^{(1:Q)} = \Yfeas \cup \{\vecf^{(q)}\}_{q \in \calI_\Omega}$} by \eqref{eq:feasible-fantasy-front} and \smashsmall{$\Ind^{(\calI)} = \Ind[\calI \subseteq \calI_\Omega]$}.
Since \smashsmall{$V(A, \vecr) = \vol(\bigcup_{\vecy \in A} [\vecy, \vecr))$} and \smashsmall{$\bigcup_{\vecy \in \Yfeas^{(1:Q)}} [\vecy, \vecr) = R \sqcup \bigcup_{q \in \calI_\Omega} A_q$}, inclusion-exclusion on that finite union gives
\begin{equation}
    \begin{aligned}
        V\bigl(\Yfeas^{(1:Q)}, \vecr\bigr) - V(\Yfeas, \vecr)
        &= \vol\Bigl(\textstyle\bigcup_{q \in \calI_\Omega} A_q\Bigr) \\
        &= \sum_{\emptyset \neq \calI \subseteq \calI_\Omega} (-1)^{|\calI|+1} \hvi^{(\calI)}
        = \sum_{\emptyset \neq \calI \subseteq [Q]} (-1)^{|\calI|+1} \hvi^{(\calI)} \Ind^{(\calI)},
    \end{aligned}
    \label{eq:incl-excl}
\end{equation}
the last step because \smashsmall{$\Ind^{(\calI)}$} annihilates exactly the terms whose $\calI$ contains an infeasible index.
This is the first equality of \eqref{eq:multilinear-expansion}, i.e.,\ the $2^Q - 1$ subset enumeration of \citet{daulton2020differentiable} written pathwise.

Now split that sum at $Q \in \calI$.
The terms with $Q \notin \calI$ are \eqref{eq:incl-excl} run over the sub-batch $\vecx^{(1:Q-1)}$, whose realized feasible index set is $\calI_\Omega \cap [Q-1]$ and whose augmented set is \smashsmall{$\Yfeas^{(1:Q-1)}$}, so they equal $B$ by \eqref{eq:const-C}.
The terms with $Q \in \calI$ are therefore \smashsmall{$V(\Yfeas^{(1:Q)}, \vecr) - V(\Yfeas^{(1:Q-1)}, \vecr)$}, which is \smashsmall{$\Dq{Q}$} on \smashsmall{$\{\indQ = 1\}$}, and $0$ on \smashsmall{$\{\indQ = 0\}$}.
This is \smashsmall{$\Dq{Q} \indQ$} by \eqref{eq:delta-Q}.
\end{proof}

\begin{definition}[Utilities and AFs]
\label{def:utilities}
For $\bullet \in \{\lrb, \lmarg, \lhard, \lsoft\}$, the utilities and AFs of interest are represented as:
\begin{equation}
    u_\bullet(\calH) \coloneqq \sum_{\emptyset \neq \calI \subseteq [Q]} (-1)^{|\calI|+1}\, \hvi^{(\calI)}\, \pi_\bullet^{(\calI)}(\calH), \quad
    \alpha_\bullet(\calH) \coloneqq \Ex[u_\bullet(\calH)], \quad
    \hat{\alpha}_{\bullet, S}(\calH) \coloneqq \frac{1}{S} \sum_{s=1}^{S} u_{\bullet, s}(\calH),
\end{equation}
where $u_{\bullet, s}$ is $u_\bullet$ at the $s$-th reparametrized fantasy draw under the $S$-sample Monte Carlo estimation and each utility uses the following PoF representations:
\begin{equation}
    \pi^{(\calI)}_{\lrb} = \pS{\calI}{\calH},\, \pi_{\lmarg}^{(\calI)} = \Ind^{(\calI \cap \calR)} \pSZ{\calI \setminus \calR}, \, \pi_{\lhard}^{(\calI)} = \Ind^{(\calI)}, \, \pi_{\lsoft}^{(\calI)} = \Ind^{(\calI \cap \calR)} \prod_{q \in \calI \setminus \calR}\prod_{l=1}^{L} \varsigma\bigl(-g_l^{(q)}/\tau\bigr).
\end{equation}
The case $\calR = [Q-1]$, for which \smashsmall{$\calHR = \calHz$}, is of primary interest to us.
Using \Cref{lem:pathwise-telescoping}, the utilities then reduce to:
\begin{equation}
    u_\bullet(\calHz) = B + \Dq{Q} \pi^{(Q)}_\bullet(\calHz)
\end{equation}
Note $\urb(\calH)$ needs only the fantasy samples that build $\calH$, so \smashsmall{$\urb(\calHz)$} needs \smashsmall{$(\vecf^{(1:Q)}, \vecg^{(1:Q-1)})$} and \smashsmall{$\urb(\calHf)$} needs \smashsmall{$\vecf^{(1:Q)}$} alone, whereas $\uhard$ and $\usoft$ also need \smashsmall{$\vecgQ$}.
\end{definition}

\subsection{Exactness of Conditional PoF by Rao-Blackwellization}
\label{app:exactness}

\begin{theorem}[Exact Conditional PoF by Rao-Blackwellization]
\label{thm:exact-rb}
For every $\vecx^{(1:Q)} \in \calX^Q$ and $\calH$ s.t. $\calHf \subseteq \calH \subseteq \calHz$:
\begin{enumerate}
\item[(i)] \textbf{Exact Conditional Expectation}: $\Ex[\uhard \mid \calH] = \urb(\calH)$ a.s.
\item[(ii)] \textbf{Exact Identity}: $\alpha_{\lrb}(\calH) = \alpha_{\lhard}$ as an identity of functions on $\calX^Q$.
\item[(iii)] \textbf{Nesting}: for $\calHf \subseteq \calH_1 \subseteq \calH_2 \subseteq \calHz$, $\urb(\calH_1) = \Ex[\urb(\calH_2) \mid \calH_1]$ a.s.
\end{enumerate}
\end{theorem}

\begin{proof}
(i) By \eqref{eq:V-S}, each $\hvi^{(\calI)}$ is a Borel function of $\vecf^{(1:Q)}$.
Thus, it is $\calHf$-measurable and $\calH$-measurable for every lattice member, and integrable by \Cref{as:finite-ref}.
Since \smashsmall{$\Ind^{(\calI)} \in \{0,1\}$}, the product is integrable too and the pull-out property gives \smashsmall{$\Ex[\hvi^{(\calI)} \Ind^{(\calI)} \mid \calH] = \hvi^{(\calI)} \pS{\calI}{\calH}$} a.s.
Applying it to each term of \eqref{eq:multilinear-expansion} and summing by linearity yields $\Ex[\uhard \mid \calH] = \urb(\calH)$ a.s.

(ii) Taking expectations in (i) and using the tower property, $\alpha_{\lhard} = \Ex[\uhard] = \Ex[\Ex[\uhard \mid \calH]] = \Ex[\urb(\calH)] = \alpha_{\lrb}(\calH)$, at each fixed \smash{$\vecx^{(1:Q)} \in \calX^Q$} separately.

(iii) By (i) at $\calH_1$ and at $\calH_2$, both members of the lattice, and the tower property, $\urb(\calH_1) = \Ex[\uhard \mid \calH_1] = \Ex[\Ex[\uhard \mid \calH_2] \mid \calH_1] = \Ex[\urb(\calH_2) \mid \calH_1]$ a.s.
\end{proof}

\subsection{The Exact Variance Gap along the Conditioning Lattice}
\label{app:variance-reduction}

\begin{theorem}[Variance Reduction with Exact Gap]
\label{thm:variance-gap}
For every $\vecx^{(1:Q)} \in \calX^Q$ and $\calH$ s.t. $\calHf \subseteq \calH \subseteq \calHz$:
\begin{enumerate}
\item[(i)] \textbf{Exact Gap}:
\begin{equation}
    \Var[\uhard] - \Var[\urb(\calH)] = \Ex\bigl[\Var[\uhard \mid \calH]\bigr] \ge 0,
    \label{eq:variance-gap}
\end{equation}
\begin{equation}
    \hspace{-15mm}\Var[\uhard \mid \calH] = \sum_{\emptyset \neq \calI_1, \calI_2 \subseteq [Q]}
    (-1)^{|\calI_1| + |\calI_2|}\, \hvi^{(\calI_1)} \hvi^{(\calI_2)}
    \bigl(\pS{\calI_1 \cup \calI_2}{\calH} - \pS{\calI_1}{\calH}\, \pS{\calI_2}{\calH}\bigr) .
    \label{eq:conditional-variance-closed-form}
\end{equation}
\item[(ii)] \textbf{Lattice Monotonicity}: for $\calHf \subseteq \calH_1 \subseteq \calH_2 \subseteq \calHz$,
\begin{equation}
    \Var[\urb(\calHf)] \le \Var[\urb(\calH_1)] \le \Var[\urb(\calH_2)] \le \Var[\uhard],
    \label{eq:variance-monotone}
\end{equation}
where each is given exactly by $\Var[\urb(\calH_1)] = \Var[\urb(\calH_2)] - \Ex[\Var[\urb(\calH_2) \mid \calH_1]]$.
\end{enumerate}
\end{theorem}

\begin{proof}
Every variance below is finite because $\uhard$ and $\urb(\calH)$ are finite subset sums of products of an $L^2$ factor $\hvi^{(\calI)}$ (\Cref{as:finite-ref}) and a factor in $[0,1]$.

(i) Since $\Ex[\uhard \mid \calH] = \urb(\calH)$ a.s.\ by \Cref{thm:exact-rb} (i), the law of total variance reads $\Var[\uhard] = \Var[\urb(\calH)] + \Ex[\Var[\uhard \mid \calH]]$, and rearranging gives \eqref{eq:variance-gap}.
Expanding $\uhard$ by \eqref{eq:multilinear-expansion} inside $\Var[\cdot \mid \calH]$ and pulling the $\calH$-measurable $\hvi^{(\calI)}$ out leaves $\Cov[\Ind^{(\calI_1)}, \Ind^{(\calI_2)} \mid \calH]$ in each term.

(ii) By \Cref{thm:exact-rb} (iii) and the same law of total variance, now at $\calH_1$, the stated gap is $\Ex[\Var[\urb(\calH_2) \mid \calH_1]] \ge 0$, which is \eqref{eq:variance-monotone} at $(\calHf, \calH_1)$ and at $(\calH_1, \calH_2)$, its last inequality being (i) at $\calH = \calH_2$.
\end{proof}

\begin{corollary}[IID-MC Estimator Variance]
\label{cor:estimator-variance}
For $S$ \emph{iid} fantasy samples and any $\calH$ of the lattice, $\Var[\hat{\alpha}_{\lhard,S}] - \Var[\hat{\alpha}_{\lrb,S}(\calH)] = S^{-1}\,\Ex[\Var[\uhard \mid \calH]] \ge 0$.
\end{corollary}

\begin{proof}
The draws being iid, $\Var[\hat{\alpha}_{\bullet,S}] = S^{-1} \Var[u_\bullet]$. Apply \eqref{eq:variance-gap} to $\bullet \in \{\lhard, \lrb\}$.
\end{proof}

\subsection{The Exact Bias of the Marginal-PoF Utility}
\label{app:pof-bias}

The following theorem gives the utility error in closed form at $Q > 1$ when using the marginal PoF instead of the feasibility indicator.

\begin{theorem}[The Exact Bias of the Marginal-PoF Utility]
\label{thm:pof-bias-covariance}
For every $\vecx^{(1:Q)} \in \calX^Q$ and $\calHf \subseteq \calHR \subseteq \calHz$, the AF values before the log-transformation satisfy
\begin{align}
    \alpha_{\lmarg}(\calHR) - \alpha_{\lhard}
    &= -\sum_{\emptyset \neq \calI \subseteq [Q]} (-1)^{|\calI|+1}\, \Cov\bigl[\hvi^{(\calI)} \Ind^{(\calI \cap \calR)},\ \Ind^{(\calI \setminus \calR)}\bigr],
    \label{eq:pof-bias-identity-joint} \\
    \Cov\bigl[\hvi^{(\calI)} \Ind^{(\calI \cap \calR)},\ \Ind^{(\calI \setminus \calR)}\bigr]
    &= \Cov\bigl[\hvi^{(\calI)} \Ind^{(\calI \cap \calR)},\ \pS{\calI \setminus \calR}{\calHR}\bigr]. \notag
\end{align}
\end{theorem}

\begin{proof}
\smashsmall{$\alpha_{\lmarg}(\calHR) = \sum_{\emptyset \neq \calI \subseteq [Q]} (-1)^{|\calI|+1} \Ex[\hvi^{(\calI)} \Ind^{(\calI \cap \calR)}]\, \Ex[\Ind^{(\calI \setminus \calR)}]$}.
The product form of \smashsmall{$\Ind^{(\calI)}$} gives \smashmini{$\Ind^{(\calI \cap \calR)} \Ind^{(\calI \setminus \calR)} = \Ind^{(\calI)}$}, so \smashsmall{$\alpha_{\lhard} = \sum_{\emptyset \neq \calI \subseteq [Q]} (-1)^{|\calI|+1} \Ex[\hvi^{(\calI)} \Ind^{(\calI \cap \calR)} \Ind^{(\calI \setminus \calR)}]$}.
Subtracting termwise, \smashsmall{$\Ex[A] \Ex[B] - \Ex[A B] = -\Cov[A, B]$} at \smashsmall{$A \coloneqq \hvi^{(\calI)} \Ind^{(\calI \cap \calR)}$} and \smashsmall{$B \coloneqq \Ind^{(\calI \setminus \calR)}$} is the first identity.
For the second, $A$ is \smashsmall{$\calHR$}-measurable and integrable, so the pull-out and tower properties give both \smashsmall{$\Ex[A B] = \Ex[A\, \pS{\calI \setminus \calR}{\calHR}]$} and \smashsmall{$\Ex[B] = \Ex[\pS{\calI \setminus \calR}{\calHR}]$}.
This completes the proof.
\end{proof}

\begin{remark}[Sign and argmax Consequences]
    \label{rem:argmax-differs-by-marginal-pof}
    $\umarg$ overestimates where $\Dq{Q}$ and the conditional PoF are negatively associated and underestimates where they are positively associated.
    The covariance depends on \smashsmall{$\vecx^{(1:Q)}$}, so the bias need not be a constant offset of $\alpha_{\lhard}$ and $\argmax \alpha_{\lmarg} = \argmax \alpha_{\lhard}$ is not guaranteed.
    The operative failure mode for BO is not a tolerably wrong value but the wrong candidate.
\end{remark}

Besides $Q = 1$, the following is a sufficient condition for the marginal PoF utility to be exact.
\begin{proposition}[When the Marginal-PoF Utility Is Exact]
\label{prop:pof-exactness-cases}
Fix $\vecx^{(1:Q)} \in \calX^Q$ and let $\calR = [Q-1]$.
If \smash{$\Cov\bigl[\vecgQ, (\vecf^{(1:Q)}, \vecg^{(1:Q-1)})\bigr] = \veczero$}, then $\alpha_{\lmarg} = \alpha_{\lhard}$.
\end{proposition}

\vspace{-3mm}
\begin{proof}
Write \smashsmall{$p_z \coloneqq \pfeas{\calHz}$} and \smashsmall{$p_N \coloneqq \pmarg$}, the latter deterministic.
Applying the argument of \Cref{thm:pof-bias-covariance} to \smash{$(\Dq{Q}, \indQ)$} gives the following:
\begin{equation}
    \alpha_{\lmarg} - \alpha_{\lhard}
    = \Ex\bigl[\Dq{Q}\bigr]\, p_N - \Ex\bigl[\Dq{Q}\, \indQ\bigr]
    = -\Cov\bigl[\Dq{Q},\ \indQ\bigr]
    = -\Cov\bigl[\Dq{Q},\ p_z\bigr].
    \label{eq:pof-bias-candidate}
\end{equation}
It therefore suffices that $p_z$ be constant a.s.
The latents are jointly Gaussian, so the vanishing cross-covariance is independence of \smashsmall{$\vecgQ$} from \smashsmall{$(\vecf^{(1:Q)}, \vecg^{(1:Q-1)})$}.
Therefore, $p_z = p_N$ a.s.
\end{proof}

\vspace{-1mm}
\begin{remark}[An Estimate of the Bias at No Extra Sampling]
\label{rem:bias-estimator}
    Both factors of the covariance in \eqref{eq:pof-bias-candidate} are \smashsmall{$\calHz$}-measurable, so the pairs \smashsmall{$(\Dq{Q}_s, p_s)$} determine an empirical estimate of $\alpha_{\lmarg} - \alpha_{\lhard}$ by \smashsmall{$\tfrac{-1}{S-1} \sum_{s=1}^{S} (\Dq{Q}_s - \overline{\Dq{Q}})(p_s - \overline{p})$} where $\bar{\cdot}$ represents the empirical mean over the fantasy samples and $p_s$ is \smashsmall{$\pfeas{\calHz}$} given the $s$-th fantasy sample.
    The estimate is unbiased for iid fantasy samples and reads off the fantasy samples for \smashsmall{$\hat{\alpha}_{\lrb,S}(\calHz)$}, so it costs no extra sampling.
    A positive estimate diagnoses $\alpha_{\lmarg} > \alpha_{\lhard}$, i.e., the overestimation in \Cref{rem:sign-cases}.
    Let \smashsmall{$p_N \coloneqq \pmarg$}.
    Combining \eqref{eq:pof-bias-candidate} with the Cauchy-Schwarz inequality and \smashsmall{$\Var[\indQ] = p_N(1 - p_N)$} gives $|\alpha_{\lmarg} - \alpha_{\lhard}| \le \sqrt{\Var[\Dq{Q}]\, p_N(1-p_N)}$.
    At a fixed $\Var[\Dq{Q}]$, this bound vanishes as $p_N \to \{0, 1\}$ and peaks at $p_N = 1/2$, so an uncertain marginal PoF is where the identity permits the largest bias.
\end{remark}

\vspace{-1mm}
Since the bias of \Cref{thm:pof-bias-covariance} does not depend on how many draws are spent, it survives in the mean squared error against the exact target.

\begin{corollary}[Mean Squared Error Against the Exact Target $\alpha_{\lhard}$]
\label{cor:mse-dominance}
For $S$ \emph{iid} draws, every $\vecx^{(1:Q)} \in \calX^Q$ and $\calHf \subseteq \calHR \subseteq \calHz$, let both estimators be scored against the same exact target by $\mathrm{MSE}[\hat{\alpha}_{\bullet,S}] \coloneqq \Ex\bigl[(\hat{\alpha}_{\bullet,S} - \alpha_{\lhard})^2\bigr]$:
\begin{enumerate}
\item[(i)] \textbf{Bias Floor of the Marginal-PoF Utility}:
\begin{equation}
    \begin{aligned}        
        \mathrm{MSE}\bigl[\hat{\alpha}_{\lmarg,S}(\calHR)\bigr]
        &= \bigl(\alpha_{\lmarg}(\calHR) - \alpha_{\lhard}\bigr)^2 + S^{-1}\, \Var[\umarg(\calHR)] \\
        &\ \ge\ \bigl(\alpha_{\lmarg}(\calHR) - \alpha_{\lhard}\bigr)^2 ,
    \end{aligned}
    \label{eq:mse-pof}
\end{equation}
a lower bound independent of $S$.
\item[(ii)] \textbf{Vanishing Error of the Rao-Blackwellized Estimator}: 
\begin{equation}
    \mathrm{MSE}[\hat{\alpha}_{\lrb,S}(\calHR)] = S^{-1}\, \Var[\urb(\calHR)] \to 0 \quad (S \to \infty).
\end{equation}
\item[(iii)] \textbf{Dominance for Sufficiently Many Samples}: if $\alpha_{\lmarg}(\calHR) \neq \alpha_{\lhard}$,
\begin{equation}
    \mathrm{MSE}[\hat{\alpha}_{\lrb,S}(\calHR)] < \mathrm{MSE}[\hat{\alpha}_{\lmarg,S}(\calHR)],
\end{equation}
for every $S > \Var[\urb(\calHR)] / (\alpha_{\lmarg}(\calHR) - \alpha_{\lhard})^2$.
\end{enumerate}
\end{corollary}

\vspace{-3mm}
\begin{proof}
Every variance below is finite by the moment bound stated after \Cref{def:improvement-regions} under \Cref{as:finite-ref}.
The draws being iid, $\Ex[\hat{\alpha}_{\bullet,S}] = \alpha_\bullet$ and $\Var[\hat{\alpha}_{\bullet,S}] = S^{-1} \Var[u_\bullet]$, as in the proof of \Cref{cor:estimator-variance}, so the bias-variance decomposition about $\alpha_{\lhard}$ reads
\begin{equation}
    \mathrm{MSE}\bigl[\hat{\alpha}_{\bullet,S}\bigr] = \bigl(\alpha_\bullet - \alpha_{\lhard}\bigr)^2 + S^{-1}\, \Var[u_\bullet] .
    \label{eq:mse-decomposition}
\end{equation}

(i) is \eqref{eq:mse-decomposition} at $\bullet = \lmarg(\calHR)$, whose squared-bias term is the square of the covariance sum \eqref{eq:pof-bias-identity-joint} of \Cref{thm:pof-bias-covariance}, dropped to the stated bound by $\Var[\umarg(\calHR)] \ge 0$ alone.

(ii) is \eqref{eq:mse-decomposition} at $\bullet = \lrb(\calHR)$, whose bias term vanishes because $\alpha_{\lrb}(\calHR) = \alpha_{\lhard}$ by \Cref{thm:exact-rb} (ii).

(iii) By (ii) and the bound of (i), $\mathrm{MSE}[\hat{\alpha}_{\lrb,S}(\calHR)] < \mathrm{MSE}[\hat{\alpha}_{\lmarg,S}(\calHR)]$ holds as soon as $S^{-1} \Var[\urb(\calHR)] < (\alpha_{\lmarg}(\calHR) - \alpha_{\lhard})^2$, which is the stated threshold on $S$, the right-hand side being nonzero by hypothesis.
Both estimators are formed from the same $S$ draws of $(\vecf^{(1:Q)}, \vecg^{(\calR)})$, so the comparison is at matched sampling cost.
\end{proof}

\subsection{Pathwise Gradients of the Rao-Blackwellized Utility}
\label{app:differentiability}

\Cref{thm:exact-rb} (ii) is an identity between expectations, equating two AF values at every \smashsmall{$\vecx^{(1:Q)}$}.
Gradient-based methods consume the pathwise gradient \smashsmall{$\nabla u_{\bullet,s}$} of the realized utility on each fantasy sample.
On such a draw, every \smashsmall{$\Ind^{(\calI)}$} is piecewise constant in \smashsmall{$\vecx^{(1:Q)}$}, so \eqref{eq:multilinear-expansion} gives \smashsmall{$\nabla \uhard = \sum_{\calI} (-1)^{|\calI|+1} \Ind^{(\calI)} \nabla \hvi^{(\calI)} = \indQ \nabla \Dq{Q}$} w.r.t.\ $\vecxQ$, and the candidate-block pathwise gradient vanishes whenever the sampled candidate is infeasible.
The following theorem establishes the corresponding result for every \smashsmall{$\calHR$} in \eqref{eq:sigma-algebras} with \smash{$\qrun \in \{0\} \cup [Q-1]$}.
That is, it applies specifically to the Gaussian-coordinate sublattice.
For notational simplicity, define the candidate index set as $\calC \coloneqq [Q] \setminus \calR$ in this section.
Additionally, we define $\calI_\calC = \calI \cap \calC = \calI \setminus \calR$ and $\calI_\calR = \calI \cap \calR$.

\begin{theorem}[Pathwise Gradient of the the RB Approach's Utility]
\label{thm:pathwise-gradients}
Fix fantasy samples, and assume $k$ admits a $C^1$ extension to an open neighborhood of $\calX \times \calX \subseteq \mathbb{R}^D \times \mathbb{R}^D$.
Let the fixed inputs $\vecx^{(\calR)}$ be pairwise distinct and held fixed during AF optimization.
Then on the open set $\{\vecx^{(\calC)} \in \calX^{Q-\qrun} \mid \vecx^{(1:Q)} \in \calXb\}$:
\begin{enumerate}
    \item[(i)] \emph{Conditional-PoF Factorization}: for every \smashsmall{$\emptyset \neq \calI \subseteq [Q]$}, \smashsmall{$\pS{\calI}{\calHR} = \Ind^{(\calI_\calR)}\, \pS{\calI_\calC}{\calHR} \quad$} a.s.,
    and for $\calI \not\subseteq \calR$ the conditional law of \smashsmall{$(\vecg^{(q)})_{q \in \calI_\calC}$} given \smashsmall{$\calHR$} is a non-degenerate $|\calI_\calC| L$-variate Gaussian whose mean and covariance are $C^1$ in \smashsmall{$\vecx^{(\calC)}$}, so that \smashsmall{$\pS{\calI_\calC}{\calHR}$} is $C^1$ there with values in $(0,1)$.
    \item[(ii)] \emph{Gradient}: every realized \smashsmall{$\Ind^{(\calI_\calR)}$} is constant in \smashsmall{$\vecx^{(\calC)}$}, and the map \smashsmall{$\vecx^{(\calC)} \mapsto \urb(\calHR)$} is locally Lipschitz, differentiable at Lebesgue-a.e. \smashsmall{$\vecx^{(\calC)}$}, with
    \begin{equation}
        \hspace{-15mm}\nabla_{\vecx^{(\calC)}}\, \urb(\calHR) = \sum_{\emptyset \neq \calI \subseteq [Q]} (-1)^{|\calI|+1}\, \Ind^{(\calI_\calR)}
        \bigl(\pS{\calI_\calC}{\calHR}\, \nabla \hvi^{(\calI)} + \hvi^{(\calI)}\, \nabla \pS{\calI_\calC}{\calHR}\bigr) ,
        \label{eq:grad-u-rb-obj}
    \end{equation}
\end{enumerate}
\end{theorem}

\begin{proof}
\smash{Fix $\qrun$ and $\vecx^{(\calC)}$ with $\vecx^{(1:Q)} \in \calXb$}.

\textbf{Non-degeneracy}: by \Cref{as:kernel} and \smash{$\varn > 0$}, the joint covariance is positive definite, which Gaussian conditioning and marginalization preserve, so the laws of \smashsmall{$(\vecg^{(q)})_{q \in \calI_\calC}$} given \smashsmall{$\calHR$} ($\calI \not\subseteq \calR$) and of \smashsmall{$\vecgQ$} given \smashsmall{$\calHg$} are non-degenerate Gaussians.

\textbf{Frozen block}: on the frozen draw, the generating vector \smashsmall{$\vecz^{(\calR)} \coloneqq \bigl(\vecf^{(1:Q)}, \vecg^{(\calR)}\bigr)$} of \smashsmall{$\calHR$} is the affine image \smashsmall{$\vecmu^{(\calR)} + L^{(\calR)} \tilde{\veceps}$}.
In batch-position order, the rows of \smashsmall{$\vecmu^{(\calR)}$} and \smashsmall{$L^{(\calR)}$} at fixed positions are built from kernel evaluations at \smashsmall{$\vecx^{(\calR)}$} and the observed inputs alone, so they are constant in \smashsmall{$\vecx^{(\calC)}$}.
In particular, every \smashsmall{$\Ind^{(\calI_\calR)}$} is constant in \smashsmall{$\vecx^{(\calC)}$}.

\textbf{$C^1$ moments}: the rows at positions $\calC$ and the conditional moments \smashsmall{$(\vecmu_{\calI_\calC}, \Sigma_{\calI_\calC})$} are $C^1$ in \smashsmall{$\vecx^{(\calC)}$}.
This is because they are compositions of $C^1$ kernel evaluations including boundary points of $\calX$ by \Cref{as:kernel} with inversion and Cholesky factorization, which are smooth on their blocks, a property preserved by the non-degeneracy step~\citep{murray2016differentiation}.

\textbf{$C^1$ orthant probability}: the Gaussian orthant probability $\Psi(\vecmu, \Sigma) \coloneqq \int_{(-\infty, 0]^d} \calN(\vecg \mid \vecmu, \Sigma)\, d\vecg$, $d \coloneqq |\calI_\calC| L$, is $C^1$ on $\{\Sigma \succ 0\}$ with the closed-form partials (see Proposition~1 of \cite{marmin2015differentiating}).
Thus, \smashsmall{$\pS{\calI_\calC}{\calHR} = \Psi(\vecmu_{\calI_\calC}, \Sigma_{\calI_\calC})$} and \smashsmall{$\pcond$} are $C^1$ on the stated set by composition because a non-degenerate Gaussian charges every non-empty open set.

\textbf{Factorization}: \smashsmall{$\Ind^{(\calI)} = \Ind^{(\calI_\calR)}\, \Ind^{(\calI_\calC)}$} by the product form of \smashsmall{$\Ind^{(\calI)}$} with \smashsmall{$\Ind^{(\calI_\calR)}$} being \smashsmall{$\calHR$}-measurable, so the pull-out property gives the factorization of (i).
The case $\calI \subseteq \calR$ is included by the convention \smashsmall{$\Ind^{(\emptyset)} = 1$}.
Hence, with the three previous steps, it proves (i).

\textbf{Local Lipschitzness}: each \smashsmall{$\hvi^{(\calI)}$} is an inclusion-exclusion term of Appendix~C of \cite{daulton2020differentiable}, hence locally Lipschitz in \smashsmall{$\vecx^{(\calC)}$} and Lebesgue-a.e.\ differentiable.

\textbf{Conclusion}: through the conditional-PoF factorization, the utility reads \smashsmall{$\urb(\calHR)$}, a finite sum of products of a locally Lipschitz, a constant and a $C^1$ factor, so it is locally Lipschitz, differentiable outside the union of the $2^Q - 1$ Lebesgue-null sets.
The product rule yields \eqref{eq:grad-u-rb-obj} with the constant \smashsmall{$\Ind^{(\calI_\calR)}$} passing through untouched.
A term with $\calI \subseteq \calR$ has \smashsmall{$\nabla \hvi^{(\calI)} = \veczero$}, since $\hvi^{(\calI)}$ reads the frozen \smashsmall{$\vecf^{(\calR)}$} alone, and has the constant probability factor \smashsmall{$\pS{\emptyset}{\calHR} = 1$}, so it drops out of \eqref{eq:grad-u-rb-obj} and the sum is effectively over $\calI \not\subseteq \calR$.
\end{proof}

\vspace{-2mm}
\begin{remark}[Comparison with the Sigmoid Indicator]
    The baseline $\usoft$ restores nonzero constraint derivatives, but for every fixed $\tau > 0$, it targets the wrong AF:
    \begin{equation}
        \alpha_{\lsoft} - \alpha_{\lhard}
        = \Ex\Bigl[\Dq{Q}\Bigl(\textstyle\prod_{l=1}^{L}\varsigma\bigl(-g_l^{(Q)}/\tau\bigr) - \indQ\Bigr)\Bigr]
        \neq 0 \text{ in general}.
        \label{eq:soft-bias}
    \end{equation}
    \smash{$\tau \to 0^+$} removes the bias only by degenerating the constraint derivative.
    By contrast, \smash{$\urb(\calH)$} is exact at every \smashsmall{$\vecx^{(1:Q)}$} and every lattice member with no smoothing and no limit (\Cref{thm:exact-rb}), and carries no tunable parameter.
\end{remark}

\subsection{Reduction to Univariate Gaussian CDFs under Sequential Greedy and Independence}
\label{app:seq-greedy}

The theorems above are quantified over the whole lattice and leave every \smash{$\pS{\calI}{\calH}$} a multivariate Gaussian CDF, which requires numerical integration.
The conditions below cut that object down to what the implementation evaluates.

\begin{assumption}[Sequential Greedy]
\label{as:seq-greedy}
\smash{$\vecx^{(1:Q-1)}$} is pairwise distinct and fixed during AF optimization.
\end{assumption}

\begin{assumption}[Objective-Constraint Independence]
\label{as:indep-obj-con}
The objective block \smash{$(f_m)_{m=1}^{M}$} and the constraint block \smash{$(g_l)_{l=1}^{L}$}, together with their noises $\veceps_y, \veceps_c$, are independent \emph{across the two blocks} a priori, so the joint posterior factorizes as \smashsmall{$p(\vecf^{(1:Q)},\vecg^{(1:Q)} \mid \calD_N) = p(\vecf^{(1:Q)} \mid Y_N)\, p(\vecg^{(1:Q)} \mid \{\vecc_n\}_{n=1}^N)$}.
\end{assumption}

\begin{assumption}[Constraint Independence]
\label{as:indep-constraints}
The $L$ constraint processes $g_1, \dots, g_L$, together with their noises $\varepsilon_{c,1}, \dots, \varepsilon_{c,L}$, are mutually independent a priori.
\end{assumption}

\vspace{-1mm}
All three hold throughout this section, of which \Cref{cor:seq-univariate} is the specialization of \Cref{thm:exact-rb,thm:variance-gap,thm:pof-bias-covariance,thm:pathwise-gradients} to \smashsmall{$\calH = \calHz$} under them, while the other statements below are new results.
Our implementation adopts constraint-wise independent GPs.
Write \smashsmall{$\calXo \coloneqq \calX \setminus \{\vecx^{(1)}, \dots, \vecx^{(Q-1)}\}$} for the candidate inputs distinct from the running trials so that \smashsmall{$\sigma_l^{(Q \mid 1:Q-1)} > 0$} for every $l \in [L]$.
\Cref{as:indep-obj-con} and \Cref{as:indep-constraints} factorize the two orthant probabilities into products of univariate Gaussian CDFs,
\begin{equation}
    \pcond = \prod_{l=1}^{L} \Phi\biggl(
        \underbrace{
            -\frac{\mu_l^{(Q \mid 1:Q-1)}}{\sigma_l^{(Q \mid 1:Q-1)}}
        }_{= t_l}
    \biggr), \quad
    \pmarg = \prod_{l=1}^{L} \Phi\biggl(-\frac{\mu_l^{(Q)}}{\sigma_l^{(Q)}}\biggr),
\label{eq:p-factorized}
\end{equation}
where \smashsmall{$\mu_l^{(Q \mid 1:Q-1)}, (\sigma_l^{(Q\mid 1:Q-1)})^2$} are computed by the conditional posterior given \smashsmall{$\calHz$}, \smashsmall{$\mu_l^{(Q)}$}, \smashsmall{$(\sigma_l^{(Q)})^2$} are the \emph{unconditional} posterior, and $t_l$ is the negated standardized violation.

\begin{proposition}[Constraint Covariance Signs the Marginal-PoF Bias]
    \label{prop:pof-bias-sign}
    For every \smashsmall{$q \in [Q-1]$} and \smashsmall{$l, l^\prime \in [L]$}, assume \smashsmall{$\Cov\bigl[g_l^{(q)},\, g_{l'}^{(Q)}\bigr] \ge 0$}.
    Then \smashsmall{$\alpha_{\lmarg} - \alpha_{\lhard} = -\Cov[\Dq{Q}, \indQ] \ge 0$} for every \smashsmall{$\vecx^{(1:Q)} \in \calX^Q$}.
    If instead \smashsmall{$\Cov\bigl[g_l^{(q)},\, g_{l'}^{(Q)}\bigr] \le 0$} for every such $q, l, l^\prime$, then $\alpha_{\lmarg} - \alpha_{\lhard} \le 0$.
\end{proposition}

\vspace{-4mm}
\begin{proof}
    We sign the covariance for the stated case, the reversed one being verbatim.
    Fix \smashsmall{$\vecf^{(1:Q)}$}.
    \smashsmall{$\Ex[\indQ \mid \calHf] = \pmarg$} is constant by \Cref{as:indep-obj-con}, so \smashsmall{$\Cov[\Dq{Q}, \indQ] = \Ex[\Cov[\Dq{Q}, \indQ \mid \calHf]]$}, and the conditional law of \smashsmall{$\vecg^{(1:Q)}$} given \smashsmall{$\calHf$} is its posterior law.
    By \Cref{def:fantasy-front}, increasing any coordinate \smashsmall{$g_l^{(q)}$} for $q \in [Q-1]$ either leaves \smashsmall{$\Yfeas^{(1:Q-1)}$} unchanged or makes \smashsmall{$\vecg^{(q)}$} infeasible, thereby removing $\vecf^{(q)}$ from \smashsmall{$\Yfeas^{(1:Q-1)}$}.
    Because this weakly enlarges \smashsmall{$\Dq{Q}$}, \smashsmall{$\vecg^{(1:Q-1)} \mapsto \Dq{Q}$} is coordinatewise non-decreasing, and \smashsmall{$\vecgQ \mapsto \indQ$} is coordinatewise non-increasing.
    Conditionally on \smashsmall{$\calHf$}, the claim is the Kahane inequality~\citep{kahane1986inegalite}~(see Proposition~5.1 of \citealp{biskup2020extrema}) applied against the independent coupling, and taking expectations completes the proof.
\end{proof}

\vspace{-1mm}
\begin{remark}[When the Sign Is Determined]
    \label{rem:sign-cases}
    The two cases of \Cref{prop:pof-bias-sign} require every entry of the cross-covariance block to carry the same sign.
    For mixed signs, no claim is made.
    The entries are posterior cross-covariances.
    The non-negative case is typical when the candidate is near the running trials relative to the data.
    Meanwhile, the reversed case requires all $Q-1$ cross-covariances to be negative simultaneously, so a single non-negative entry among them becomes increasingly likely as $Q$ grows.
    Under \Cref{as:indep-constraints}, the block reduces to the $L(Q-1)$ covariances, so which case holds is a per-candidate runtime check rather than a property of the kernel class.
    Informally, whenever the non-negative case does hold, \Cref{prop:pof-bias-sign} says $\alpha_{\lmarg}$ overestimates exactly at the candidates closest to the running trials, so it may be hard for $\alpha_{\lmarg}$ to maintain the diversity within a batch.
\end{remark}

\begin{corollary}[Sequential-Greedy Univariate Form]
\label{cor:seq-univariate}
For every $\vecx^{(1:Q)} \in \calX^Q$:

\vspace{-2mm}
\begin{enumerate}
\item[(i)] \textbf{Utility and AF Value}:
\begingroup\setlength{\abovedisplayskip}{2pt}\setlength{\belowdisplayskip}{2pt}
  \begin{equation}
      \urb = B + \Dq{Q}\, \pcond ~ \text{a.s.},\,\text{so} ~\alpha_{\lhard} = \Ex\bigl[B + \Dq{Q}\, \pcond\bigr] .
      \label{eq:rb-collapse}
  \end{equation}
  \item[(ii)] \textbf{Variance Gap}:
  \begin{equation}
      \Var[\uhard] - \Var[\urb] = \Ex\bigl[\bigl(\Dq{Q}\bigr)^2\, \pcond\,(1-\pcond)\bigr] \ge 0 .
      \label{eq:variance-gap-univariate}
  \end{equation}
  For $S$ iid draws, $\Var[\hat{\alpha}_{\lhard,S}] - \Var[\hat{\alpha}_{\lrb,S}] = S^{-1}\, (\Var[\uhard] - \Var[\urb]) \geq 0$.
  \item[(iii)] \textbf{Marginal-PoF Bias}: the marginal-PoF utility $\umarg$ satisfies
  \begin{equation}
      \alpha_{\lmarg} - \alpha_{\lhard}
      = -\Cov\bigl[\Dq{Q},\ \pcond\bigr]
      = -\Cov\bigl[\Dq{Q},\ \indQ\bigr].
      \label{eq:pof-bias-identity}
  \end{equation}
  In particular, $\mathrm{MSE}[\hat{\alpha}_{\lrb, S}] < \mathrm{MSE}[\hat{\alpha}_{\lmarg, S}]$ for every $S > \Var[u_{\lrb}] / (\alpha_{\lmarg} - \alpha_{\lhard})^2$ if $\alpha_{\lmarg} \neq \alpha_{\lhard}$.
  \item[(iv)] \textbf{Pathwise Candidate Gradient}: Fix fantasy samples. On $\calXo$, $\pcond$ is $C^1$ in $\vecxQ$ with values in $(0,1)$, and $\vecxQ \mapsto \urb$ is locally Lipschitz, differentiable at Lebesgue-a.e. $\vecxQ$, with
  \begin{equation}
      \nabla_{\vecxQ} \urb = \pcond\, \nabla \Dq{Q} + \Dq{Q}\, \nabla \pcond,
      ~ \nabla B = \veczero ,
      \label{eq:grad-u-rb}
  \end{equation}
  \begin{equation}
      \nabla \pcond = \sum_{l=1}^{L} \phi(t_l) \, \nabla_{\vecxQ}t_l \prod_{l^\prime \neq l} \Phi(t_{l^\prime}),
      \label{eq:grad-pcond}
  \end{equation}
  a combination with strictly positive weights of $L$ univariate terms.
  \end{enumerate}
\endgroup
\end{corollary}

\vspace{-4mm}
\begin{proof}
(i) $B$ and \smashsmall{$\Dq{Q}$} are \smashsmall{$\calHz$}-measurable, so pulling them out of \smashsmall{$\Ex[\cdot \mid \calHz]$} in \smashsmall{$\uhard = B + \Dq{Q} \indQ$} of \eqref{eq:multilinear-expansion} gives \smashsmall{$\urb(\calHz) = B + \Dq{Q} \pfeas{\calHz}$} by \Cref{thm:exact-rb} (i), and \smashmini{$\pfeas{\calHz} = \pcond$} by \Cref{as:indep-obj-con}.
The AF identity is \Cref{thm:exact-rb} (ii) at \smashsmall{$\calH = \calHz$}.

(ii) \smashsmall{$\indQ \mid \calHz$} is Bernoulli \smashsmall{$\pcond$}, so \smashsmall{$\Var[\uhard \mid \calHz] = (\Dq{Q})^2 \pcond (1 - \pcond)$} when \smashsmall{$\calH = \calHz$} in \eqref{eq:variance-gap}, and \Cref{cor:estimator-variance} at \smashsmall{$\calH = \calHz$} gives the estimator form.

(iii) This is \eqref{eq:pof-bias-candidate} at \smash{$\pfeas{\calHz} = \pcond$}.
The latter follows from \Cref{cor:mse-dominance}.

(iv) Under \Cref{as:seq-greedy}, \Cref{thm:pathwise-gradients} applies with $\calR=[Q-1]$, so \smashsmall{$\calHR=\calHz$} and the stated open set is \smashsmall{$\calXo$}.
With \eqref{eq:p-factorized}, \smashsmall{$p \coloneqq \pcond$} is $C^1$ in \smashsmall{$\vecxQ$} with values in $(0,1)$.
On the frozen draw, $B$ is built from the realized fantasies at the fixed \smashsmall{$\vecx^{(1:Q-1)}$} alone (see \Cref{thm:pathwise-gradients}), so $\nabla B=\veczero$.
Meanwhile, \smashsmall{$\Dq{Q}$} is locally Lipschitz by the step at $\calI=\{Q\}$.
Hence, \smashsmall{$\urb(\calHz)=B+\Dq{Q}p$} is locally Lipschitz, differentiable at Lebesgue-a.e.\ \smashsmall{$\vecxQ$}, and the product rule gives \eqref{eq:grad-u-rb}.
The chain rule on \eqref{eq:p-factorized} gives \eqref{eq:grad-pcond}, with \smashsmall{$\phi(t_l) \prod_{l^\prime \neq l} \Phi(t_{l^\prime})>0$} as $\phi>0$ and $\Phi\in(0,1)$.
\end{proof}

\begin{figure}[t]
  \centering
  \includegraphics[width=\linewidth]{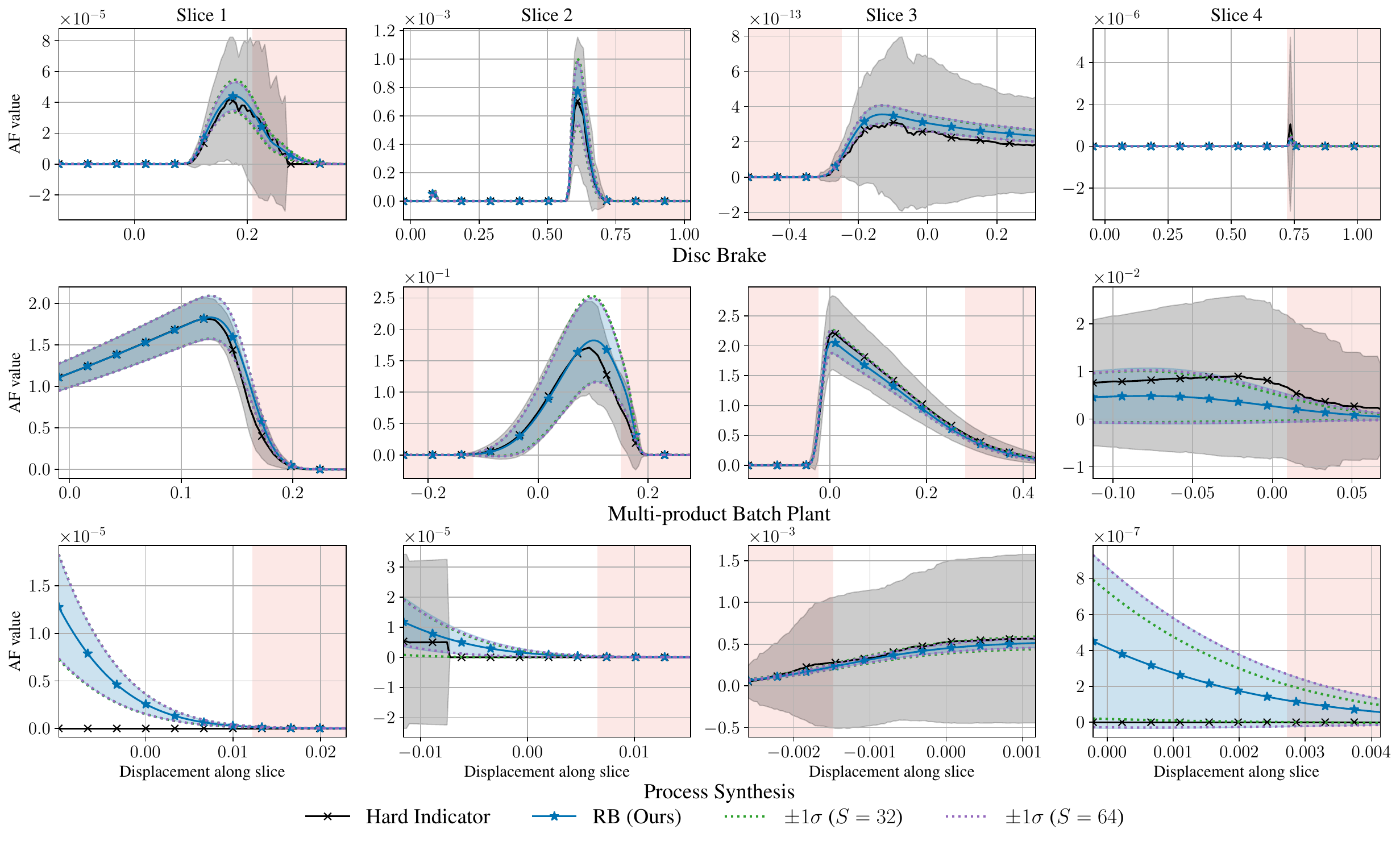}

  \vspace{-3mm}
  \caption{
    Empirical verification of the variance reduction in \Cref{cor:seq-univariate} (ii) with $Q=8$.
    Rows show Disc Brake, Multi-product Batch Plant, and Process Synthesis; columns show four slices of the AF.
    Lines and shaded bands denote the mean and $\pm 1\sigma$ of the AF estimates from the RB and hard-indicator approaches ($S=128$ each), computed over $30$ independent runs with different random seeds.
    The dotted lines denote the standard deviation of the AF estimation by the RB with $S \in \{32,64\}$.
    Red shaded areas mark the infeasible regions.
  }
  \label{fig:variance-reduction-slices}
\end{figure}

\Cref{fig:variance-reduction-slices} empirically verifies \Cref{cor:seq-univariate} (ii) on 1D slices of the AF with $Q=8$ and $N=100$ observations.
We omitted the 2D problems (TNK and SRN) because the standard deviation was almost zero for both methods.
Each slice was chosen by (1) sampling a feasible point, (2) computing the fraction of feasible points along each of several slices through it, and (3) picking a slice whose feasible fraction lies between 30\% and 70\%.
We avoided fractions close to $0$ or $1$ because a constant prediction of $0$ or $1$ is already accurate there, making the gap between the hard indicator and our approach hard to see.
The shaded band is consistently narrower for our approach than for the hard indicator except for \textbf{Bottom Left} and \textbf{Bottom Right}.
In these slices, the hard indicator returns exactly zero because no fantasy sample is feasible, whereas our approach still yields non-zero AF values thanks to the numerically stable computation of the tail probability.
Furthermore, the variance reduction persists even with a sample size four times smaller ($S=32$), where the variance is already lower than that of the hard indicator with $S=128$.
The slice at \textbf{Top Right} illustrates the regime where the hard indicator gives non-smooth estimates, implying that the feasibility of fantasy samples varies substantially.
\Cref{cor:estimator-variance} shows that the variance gap between the two estimators with iid samples is largest in such regions, and our method reduces the variance there.

The gradient behavior can also be analyzed.

\begin{proposition}[Exact Log-PoF Gradient]
\label{prop:log-pcond-grad}
On \smash{$\calXo$}, the exact log-gradient of the candidate PoF is
\begin{equation}
    \nabla_{\vecxQ} \log \pcond = \sum_{l=1}^{L} \frac{\phi(t_l)}{\Phi(t_l)}\, \nabla_{\vecxQ} t_l.
    \label{eq:log-pcond-grad}
\end{equation}
\end{proposition}

\vspace{-4mm}
\begin{proof}
Write $\lambda(t) \coloneqq \phi(t)/\Phi(t)$, so \eqref{eq:p-factorized} reads \smashsmall{$\pcond = \prod_{l=1}^{L}\Phi(t_l)$}.
By \Cref{cor:seq-univariate} (iv), \smashsmall{$\pcond \in (0,1)$} and each $t_l$ is $C^1$ on \smash{$\calXo$}, so \smashmini{$\log\pcond = \sum_{l=1}^{L}\log\Phi(t_l)$} is $C^1$ there, and the chain rule with $\Phi'=\phi$ gives \smashsmall{$\nabla\log\pcond = \sum_{l=1}^{L}\lambda(t_l)\,\nabla t_l$}, i.e., \eqref{eq:log-pcond-grad}.
\end{proof}

\vspace{-1mm}
\begin{lemma}[Tail Behavior of the Exact Log-PoF Score]
\label{lem:log-pcond-tail}
The coefficient \smashsmall{$\phi(t)/\Phi(t)$} of \eqref{eq:log-pcond-grad}, as a function of $t \in \mathbb{R}$, satisfies \smashsmall{$\phi(t)/\Phi(t) = -t + O(|t|^{-1})$} as $t \to -\infty$ and \smashsmall{$\phi(t)/\Phi(t) \to 0$} as $t \to +\infty$.
\end{lemma}

\vspace{-4mm}
\begin{proof}
Set $t \to -\infty$. The inverse Mills ratio gives \smashsmall{$\lambda(t) = \phi(-t)/(1-\Phi(-t)) = -t + O(|t|^{-1})$}.
The second claim follows since \smashsmall{$\Phi(t)\to1$} and \smashsmall{$\phi(t)\to0$} as $t\to+\infty$.
\end{proof}

\begin{remark}[Comparison of the Log-PoF Score and the Sigmoid Relaxation]
\label{rem:log-pcond-vs-sigmoid}
The log-gradients of the sigmoid approach are \smashsmall{$\partial_t \log\varsigma(t) = 1 - \varsigma(t)$} at \smashsmall{$t \coloneqq -g_l^{(Q)}/\tau$}, whereas our approach has \smashsmall{$\lambda(t_l) \coloneqq \phi(t_l)/\Phi(t_l)$} at $t_l$.
The sigmoid's log-gradients vanish as $t \to \infty$ and saturate at $1$ as $t \to -\infty$.
Thus, on the infeasible tail, its gradients approach the violation-independent \smashsmall{$\nabla g_l^{(Q)}/\tau$} and no longer separate a mild violation from a severe one.
The coefficient of \Cref{lem:log-pcond-tail} instead grows unboundedly as \smashsmall{$\lambda(t_l) = -t_l + O(|t_l|^{-1})$} with no temperature parameter, while still vanishing on the feasible tail.
\end{remark}

\begin{remark}[Role of the Three Assumptions]
\label{rem:role-of-three-assumptions}
The three conditions jointly make the univariate form the operative estimator.
Each is sufficient, and dropping one leaves nothing to enforce its conclusion rather than negating it.

\begin{enumerate}
    \item Without \Cref{as:seq-greedy}, \smashsmall{$\vecx^{(1:Q-1)}$} is no longer globally fixed during joint batch optimization. However, whenever a subset $\calR$ of batch points is held fixed, its contribution can still be cached within the corresponding block subproblem.
    Although this requires evaluating the \smashsmall{$O(2^{Q - |\calR|})$} inclusion-exclusion terms, the assumption does not affect the validity of our RB results,
    \item Without \Cref{as:indep-obj-con}, the conditioning on \smash{$\vecf^{(1:Q)}$} inside \smash{$\calHz$} shifts the constraint mean and couples the $L$ constraints even when they are a priori independent.
    Since each of them explains part of the same objective draw, \smashsmall{$\pfeas{\calHz}$} need not factorize and is in general an $L$-dimensional Gaussian CDF, and
    \item Without \Cref{as:indep-constraints}, the $L$ constraints are correlated a priori, and \smash{$\pcond$} is again in general an $L$-dimensional Gaussian CDF.
\end{enumerate}
A correlated objective-constraint block needs a matrix-valued multi-output kernel with a non-zero cross-block, of which the latent Kronecker structure of \citet{lin2025scalable,watanabe2025derivation} is a computationally tractable choice.
\Cref{tab:assumption-cases} summarizes the resulting form of \smashsmall{$\pS{\calI_\calC}{\calHR}$}.
\end{remark}

\begin{table}[t]
\centering
\caption{
    Form of \smashsmall{$\pS{\calI_\calC}{\calHR}$} and the number of AF terms by assumption ($2^3 = 8$ combinations).
    SG, OC Independence (objective-constraint), and C Independence (constraint) denote \Cref{as:seq-greedy,as:indep-obj-con,as:indep-constraints}, respectively.
    $\calI_\calC = \calI \setminus \calR$ is the unfixed part of $\calI$ defined in \Cref{app:differentiability}.
}
\vspace{1mm}
\label{tab:assumption-cases}
  \begin{tabular}{ccccc}
  \toprule
  SG & OC Independence & C Independence & Form of $\pS{\calI_\calC}{\calHR}$ & AF Terms \\
  \midrule
  Yes & Yes & Yes & Product of univariate CDFs & $1$ \\
  Yes & No & Yes & $L$-dimensional CDF & $1$ \\
  Yes & No & No & $L$-dimensional CDF & $1$ \\
  Yes & Yes & No & $L$-dimensional CDF & $1$ \\
  No & Yes & Yes & Product of $|\calI_\calC|$-dimensional CDFs & $2^{|\calC|}-1$ \\
  \multicolumn{3}{l}{The other three cases} & $|\calI_\calC| L$-dimensional CDF & $2^{|\calC|}-1$ \\
  \bottomrule
  \end{tabular}

  \vspace{-2mm}
\end{table}

\section{Detailed Experimental Setup}
\label{appx:experimental-setup}

\paragraph{Baseline Methods.}

Optuna \texttt{GPSampler} uses Mat\'{e}rn-5/2 kernel with gradient-based MAP estimation for the kernel hyperparameters to achieve good performance.
The AF uses the number of fantasy samples $S=128$ following \citep{daulton2020differentiable}.
Optuna optimizes the AF using L-BFGS-B with multi-start local searches~\citep{irie2025batch} where Optuna restarts L-BFGS-B $10$ times.
Since Optuna \texttt{GPSampler} currently supports the sigmoid approach, we directly use it in our experimental pipeline, and all our implementation, except for the PoF term computation, shares the \texttt{GPSampler} pipeline for fair comparison.
The exceptions are the baselines $q$ParEGO and $q$HVKG, which use \texttt{BoTorchSampler} from Optuna Integration.
See \texttt{qparego\_candidates\_func} and \texttt{qhvkg\_candidates\_func} in Optuna Integration v5.0.0 for the AF implementation details.

Among many TPE Implementation variants including Hyperopt~\citep{bergstra2015hyperopt} and HpBandSter~\citep{falkner2018bohb}, Optuna mostly follows the recommended setup detailed by \citet{watanabe2023tree}.
The multi-objective optimization part of TPE follows MOTPE~\citep{ozaki2020multiobjective,ozaki2022multiobjective} and the constrained part follows joint c-TPE~\citep{watanabe2026optuna}, which is the joint modeling variant of c-TPE~\citep{watanabe2022c}.

\paragraph{Implementation details.}
All experiments are implemented in Python 3.12.12 using Optuna v5.0.0, OptunaHub v0.5.0,
Optuna Integration v5.0.0, BoTorch v0.18.1, GPyTorch v1.15.2,
PyTorch 2.13.0+cpu, and SciPy 1.18.1.
We use the OptunaHub registry~\citep{ozaki2026optunahub} at commit \nolinkurl{abac65b96fef633bba86b85544da12ee473ffdd4}.
\paragraph{Machine specifications.}
All experiments are run on a single machine with an Intel\textsuperscript{\textregistered} Core\textsuperscript{TM} Ultra 7 155H CPU (22 logical CPUs) and 16\,GB RAM, running Arch Linux.

\begin{figure}[t]
  \centering
  \includegraphics[width=\linewidth]{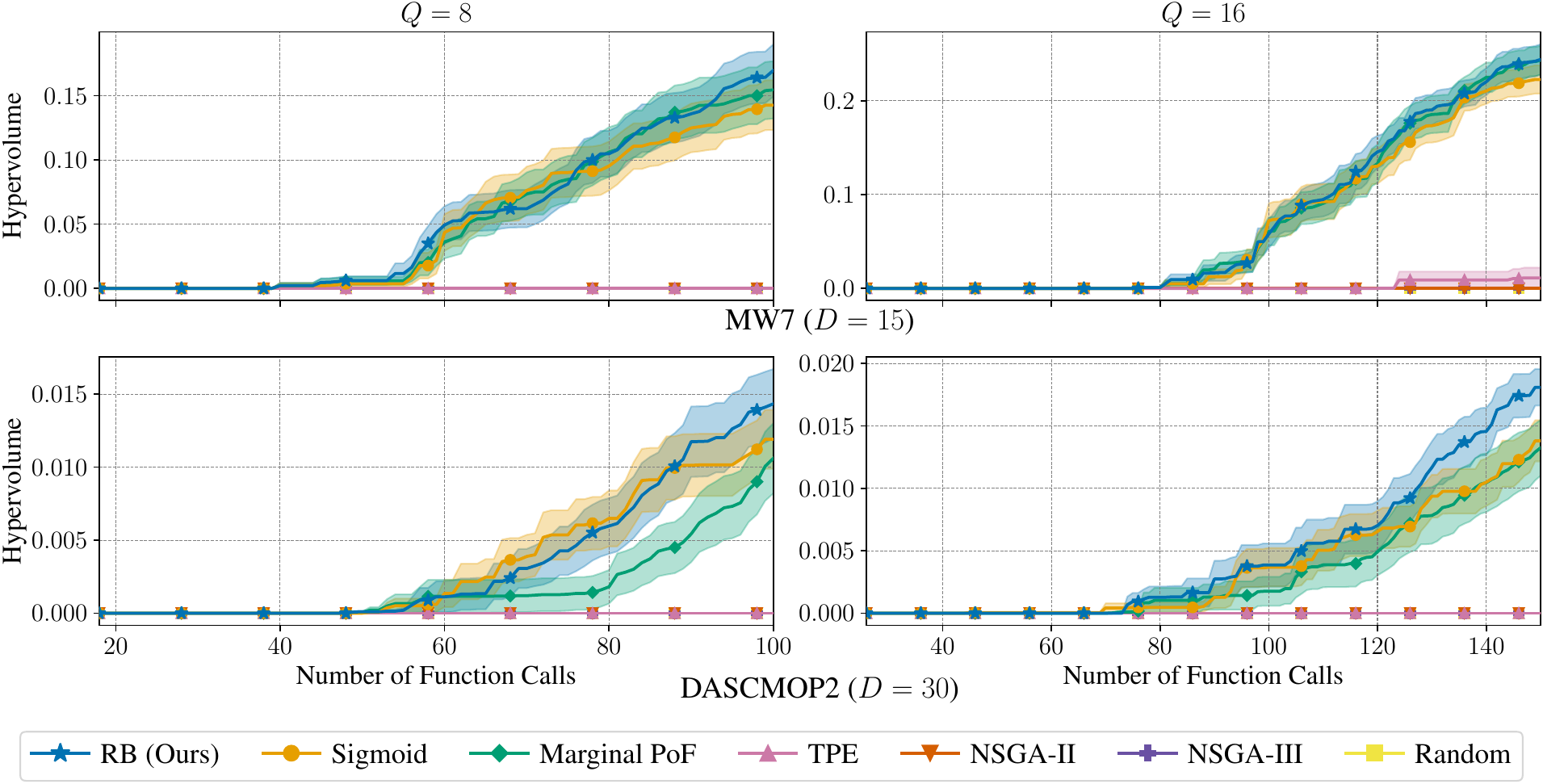}

  \vspace{-3.5mm}
  \caption{
    Hypervolume of the feasible observations found versus the number of completed function evaluations (higher is better) on high-dimensional problems.
    Rows show MW7 ($d{=}15$) and DASCMOP2 ($d{=}30$); columns correspond to the batch sizes $Q\in\{8,16\}$.
    Lines and shaded bands denote the mean and the standard error, respectively, both computed over $20$ independent runs with different random seeds.
  }
  \label{fig:high-dim-results}
  \vspace{-3mm}
\end{figure}

\begin{figure}[t]
  \centering
  \includegraphics[width=\linewidth]{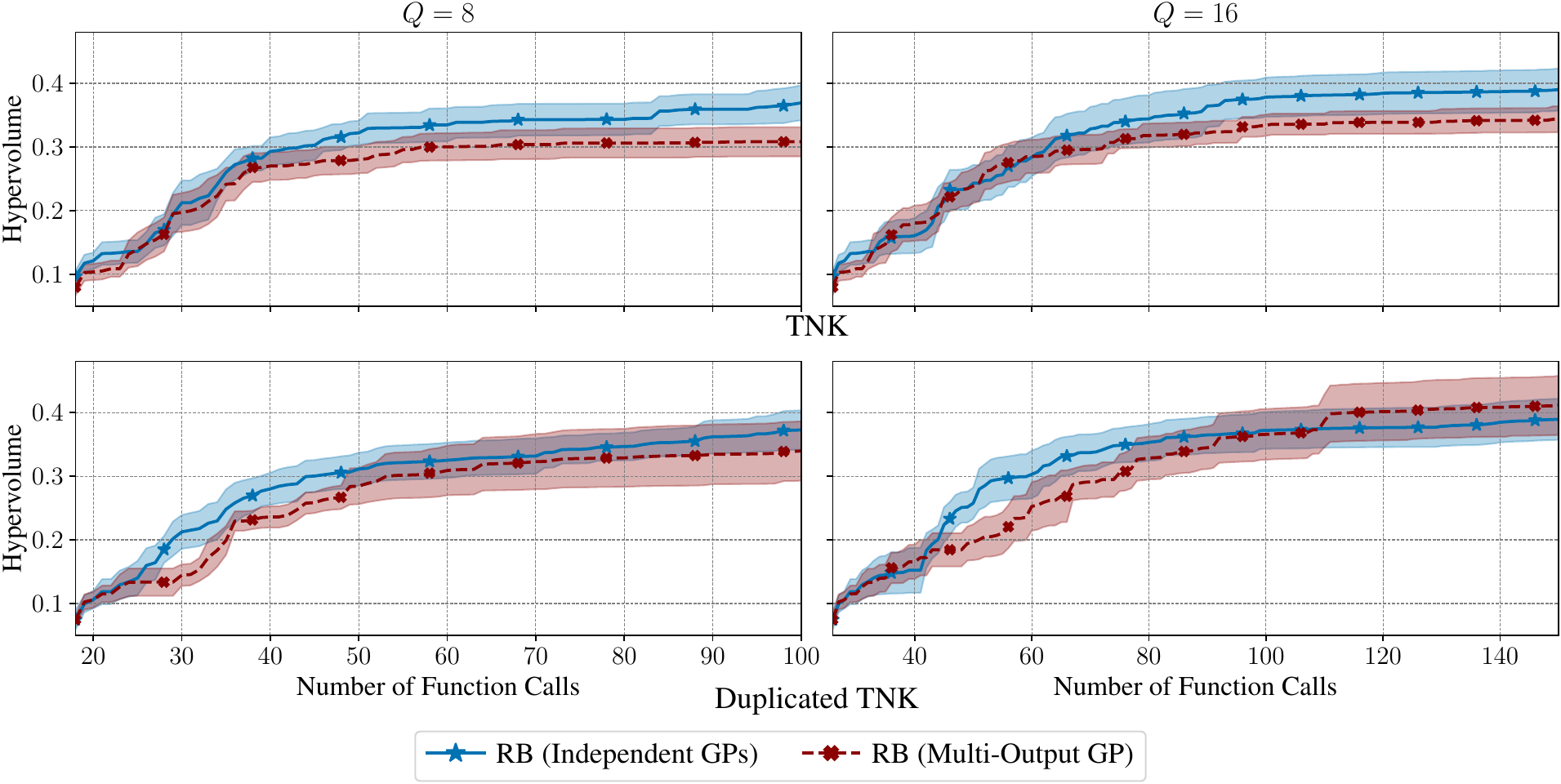}

  \vspace{-3.5mm}
  \caption{
    Hypervolume of the feasible observations found versus the number of completed function evaluations (higher is better) to benchmark the RB approach using multi-output GP.
    Rows show TNK and a modified TNK that duplicates a looser constraint five times (Duplicated TNK); columns correspond to the batch sizes $Q\in\{8,16\}$.
    Lines and shaded bands denote the mean and the standard error, respectively, both computed over $5$ independent runs with different random seeds.
  }
  \label{fig:mogp}
  \vspace{-2mm}
\end{figure}

\section{Additional Experiments}
\label{sec:additional-experiments}

\subsection{High-Dimensional Problems.}
The setup follows the main experiments in \Cref{sec:experiments}.
We used MW7 ($M{=}2, L{=}2, d{=}15, p_{\mathrm{feas}} < 10^{-4}\%$) and DASCMOP2 ($M{=}2, L{=}11,d{=}30, p_{\mathrm{feas}}\simeq 1.5\%$) with a difficulty of $2$ from the BoTorch and \texttt{pymoo} test suites, respectively.
MW7 has a discontinuous Pareto front, so feasibility must be properly accounted for.
DASCMOP2 with a difficulty of $2$ has a small feasible fraction.
\Cref{fig:high-dim-results} shows that our approach exhibited stable performance on both problems.

\subsection{Constraint Correlation Modeling by Multi-Output GP.}
To briefly analyze the behavior of our approach when using multi-output GP, we ran the RB approach with and without multi-output GP.
We used TNK and a modified TNK that duplicated the looser constraint $c_1(x_1, x_2) = 1 + 0.1\cos(16\,\mathrm{atan2}(x_1, x_2)) - x_1^2 - x_2^2 \leq 0$ five times (Duplicated TNK).
The two constraints in TNK are negatively correlated, while Duplicated TNK has strong positive correlation among the copies of $c_1$.
\Cref{fig:mogp} shows that RB (Multi-Output GP) underperformed on TNK.
This result is consistent with the report of \citet{zhang2023dependence}, where the authors observed negative transfer of multi-output GP-based BO.
Meanwhile, RB (Multi-Output GP) recovered the performance on Duplicated TNK, showing its advantage when constraints are positively correlated.
However, RB (Multi-Output GP) took roughly $5.5$ and $9$ minutes per run for $Q=8,16$, respectively, whereas the independent variant took only $0.5$ and $1$ minute.
Furthermore, multi-output GPs inherently require careful handling~\citep{hvarfnerpitfalls}.
For example, the correlation is misspecified in the small-sample regime even under perfect alignment, and kernel hyperparameter fitting becomes more difficult.
In fact, the bottom row shows that RB (Multi-Output GP) yielded only marginal improvement under perfect alignment.
We cannot conclude the superiority of independent GPs due to our limited experiments on multi-output GP, but, together with the evidence provided by the prior work, our recommendation is to use independent GPs.

\begin{figure}[t]
  \centering
  \includegraphics[width=\linewidth]{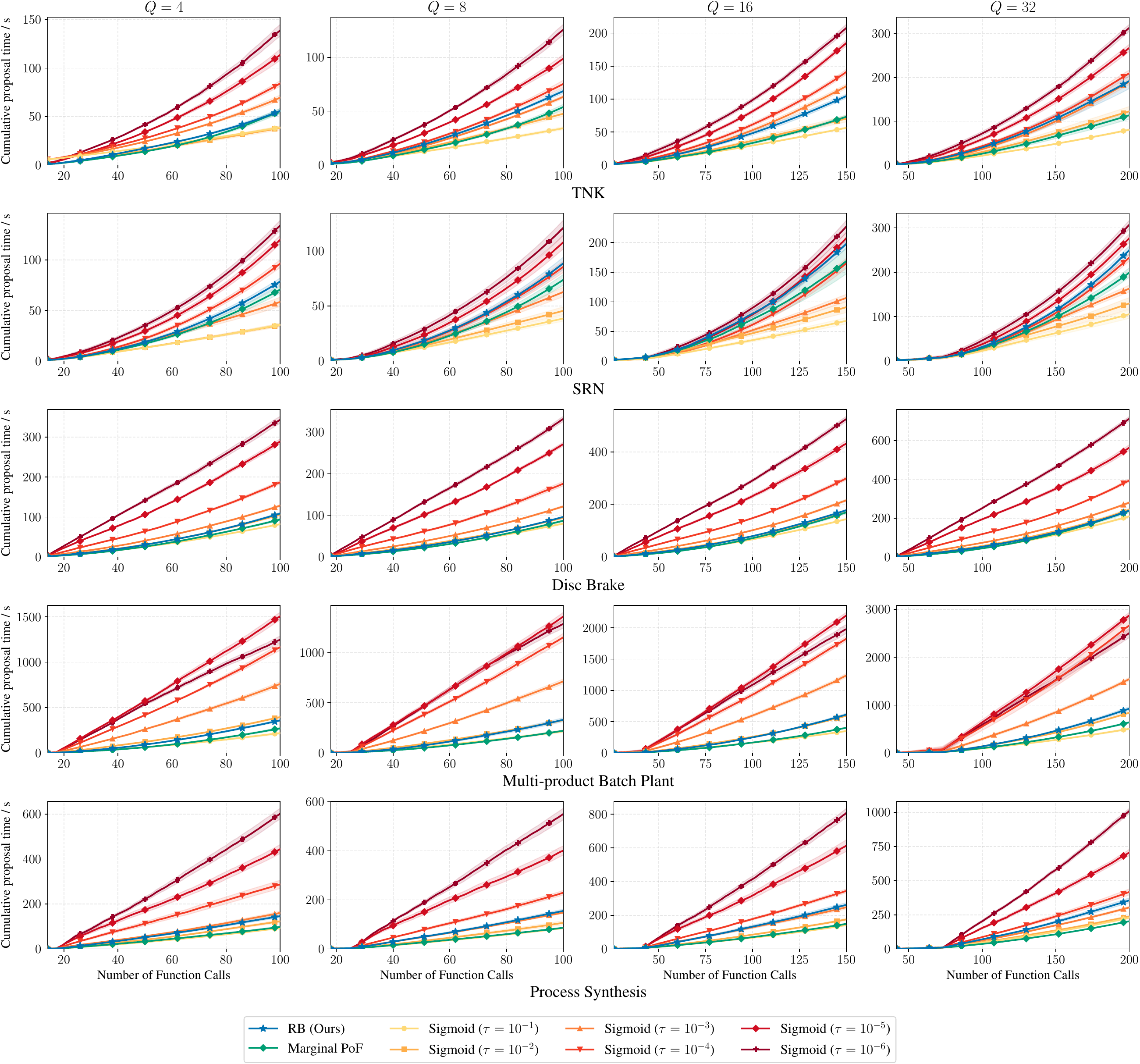}

  \vspace{-3mm}
  \caption{
    Cumulative wall-clock time spent proposing candidates versus the number of completed function evaluations.
    Rows show TNK, SRN, Disc Brake, Multi-product Batch Plant, and Process Synthesis; columns correspond to $Q\in\{4,8,16,32\}$.
    Times accumulate from the beginning of each run and include both GP fitting and AF optimization.
    Lines and shaded bands denote means and standard errors, respectively, both computed over $10$ independent runs with different random seeds.
  }
  \label{fig:runtime-histories}
  \vspace{-3mm}
\end{figure}

\subsection{Runtime Comparison.}

\Cref{fig:runtime-histories} reports cumulative proposal time, including both GP fitting and AF optimization.
The higher cumulative cost at smaller $\tau$ is consistent with the runtime comparison in \Cref{fig:runtime-workers} and the convergence analysis in \Cref{fig:small-tau-effects}.
These runs follow each method's own search history, so their costs also reflect differences in the fitted GPs and feasible Pareto fronts.
In particular, the low runtimes of the sigmoid approach with large $\tau$ on TNK and SRN coincide with repeated infeasible proposals and HV stagnation (\Cref{fig:feasible-rate,fig:hv-workers}).

\begin{figure}[t]
  \centering
  \includegraphics[width=\linewidth]{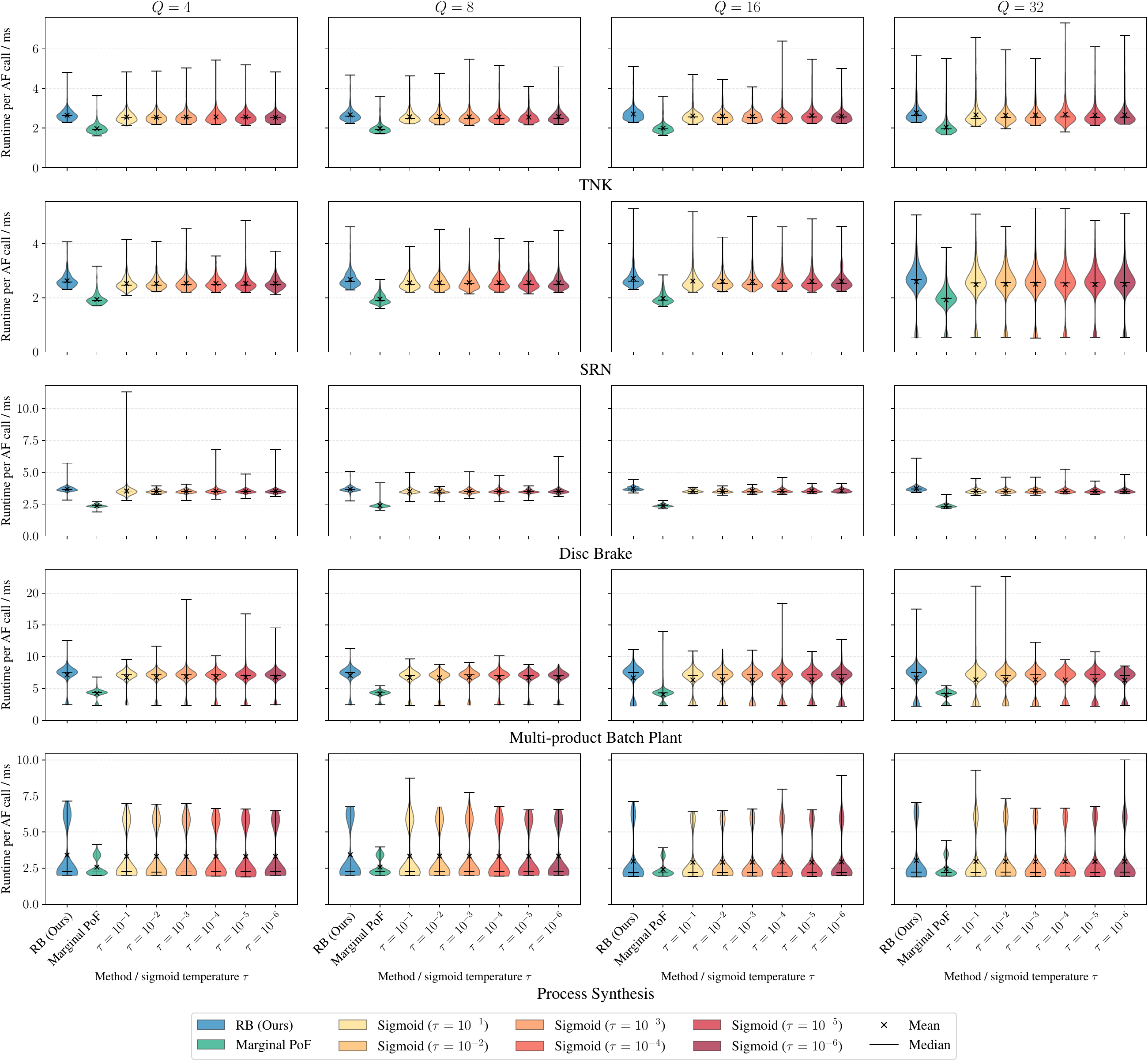}

  \vspace{-3mm}
  \caption{
    Wall-clock time per AF call, evaluating both the value and its gradients.
    Rows show TNK, SRN, Disc Brake, Multi-product Batch Plant, and Process Synthesis; columns correspond to $Q\in\{4,8,16,32\}$.
    For each seed and $Q$, TPE provides $100-Q$ completed observations and $Q-1$ running points.
    All approaches share the fitted GPs, $32$ sampled candidate locations, and $S=128$ fantasy samples.
    Each violin pools the calls at these $32$ locations over $10$ random seeds; crosses and central horizontal bars indicate means and medians, respectively.
    Whiskers show the minimum and maximum observed times.
    GP fitting and AF optimization are outside the timed region.
  }
  \label{fig:acqf-call-runtime}
  \vspace{-4mm}
\end{figure}

To isolate the cost of an individual AF call, \Cref{fig:acqf-call-runtime} uses the same TPE histories, fitted GPs, fantasy seeds, and candidate locations across methods.
Each timed call evaluates both the AF value and its gradients; GP fitting and AF optimization are excluded.
RB and the sigmoid approach have similar per-call costs, with little dependence on $\tau$, consistent with the computational analysis in \Cref{sec:practical}.
Together with \Cref{fig:small-tau-effects}, this supports attributing the longer proposal times at small $\tau$ to more AF calls rather than more expensive individual calls.

\subsection{Inverted Generational Distance}
\label{sec:igd-results}

\begin{figure}[t]
  \centering
  \includegraphics[width=\linewidth]{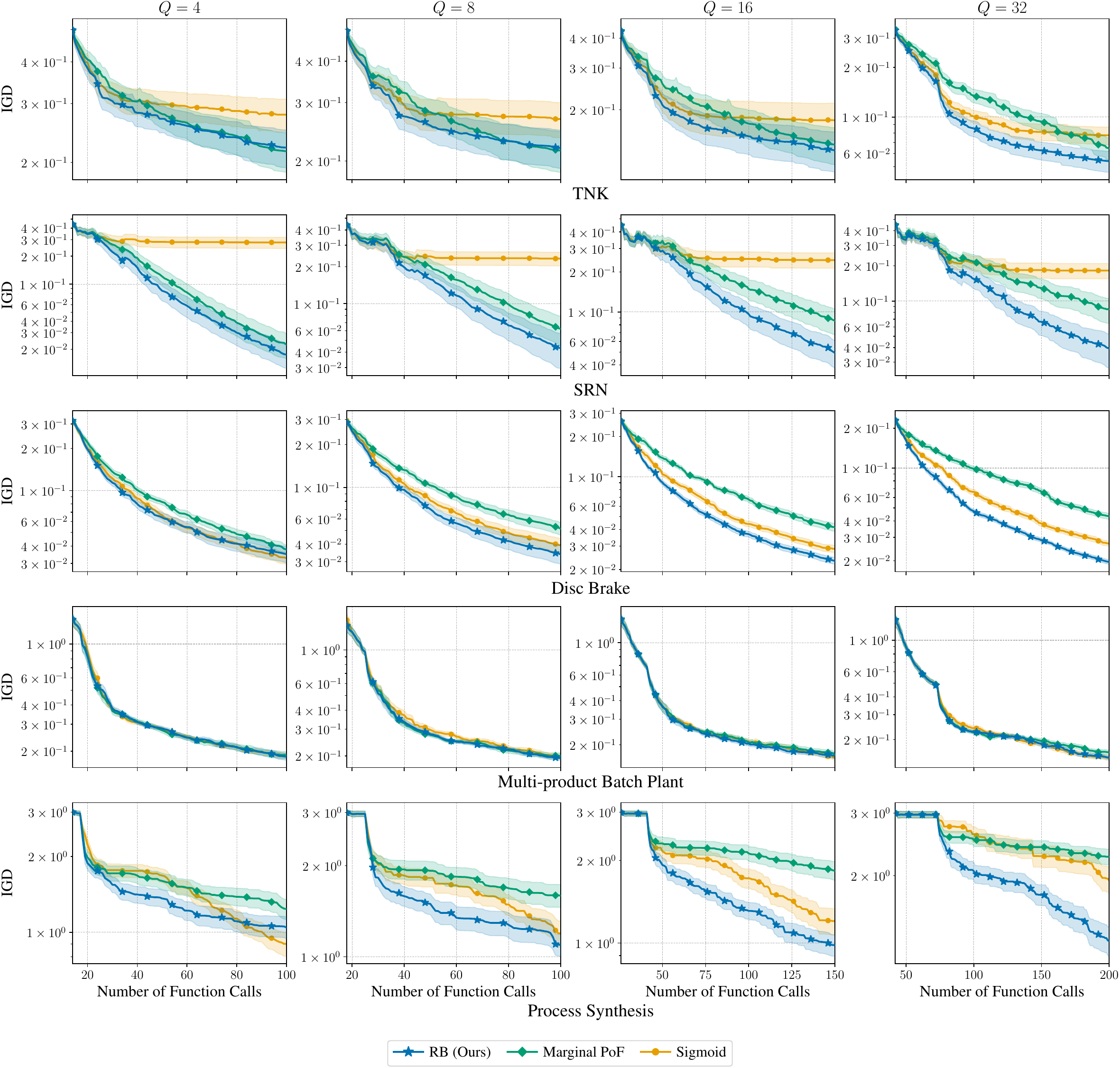}

  \vspace{-3mm}
  \caption{
    Inverted generational distance (IGD; lower is better)~\citep{coello2004study} versus the number of completed function evaluations.
    Rows show TNK, SRN, Disc Brake, Multi-product Batch Plant, and Process Synthesis; columns correspond to $Q\in\{4,8,16,32\}$.
    At each evaluation, IGD is computed from the nondominated feasible observations accumulated so far.
    Distances are normalized by the objective-wise ideal--nadir ranges of a fixed reference front shared across methods and runs.
    Lines and shaded bands denote the mean and standard error over available runs that have found at least one feasible point, using up to $30$ independent random seeds.
    Note that IGD can be computed only after one feasible point is found.
  }
  \label{fig:igd-histories}
  \vspace{-3mm}
\end{figure}

\Cref{fig:igd-histories} complements the HV results in \Cref{fig:hv-workers} with inverted generational distance (IGD).
IGD averages the distance from each reference-front point to its nearest nondominated feasible observation, quantifying a better approximation across the front.
For each problem, we construct a reference front from its mathematical formulation.

RB generally achieves lower IGD than the sigmoid and marginal-PoF approaches, especially at larger $Q$.
The sigmoid approach again stagnates on TNK and SRN, consistent with the HV histories in \Cref{fig:hv-workers}.
This stagnation occurs because repeated evaluations of similar infeasible points leave the nondominated feasible set unchanged, so IGD cannot improve.
By spending fewer evaluations on such infeasible points, RB can accumulate feasible trade-offs that fill gaps in the front approximation and reduce IGD (\Cref{prop:method-sigmoid-smoothing-bias,fig:tnk-acqf-q4}).
Similarly, accounting for running-point dependence can redirect evaluations from redundant candidates toward less represented parts of the feasible front, helping RB improve coverage within the same budget relative to marginal PoF (\Cref{thm:method-marginal-pof-bias,fig:tnk-q16-pof-landscape}).

\begin{figure}[!p]
  \centering
  \vspace{-4mm}
  \includegraphics[width=\linewidth]{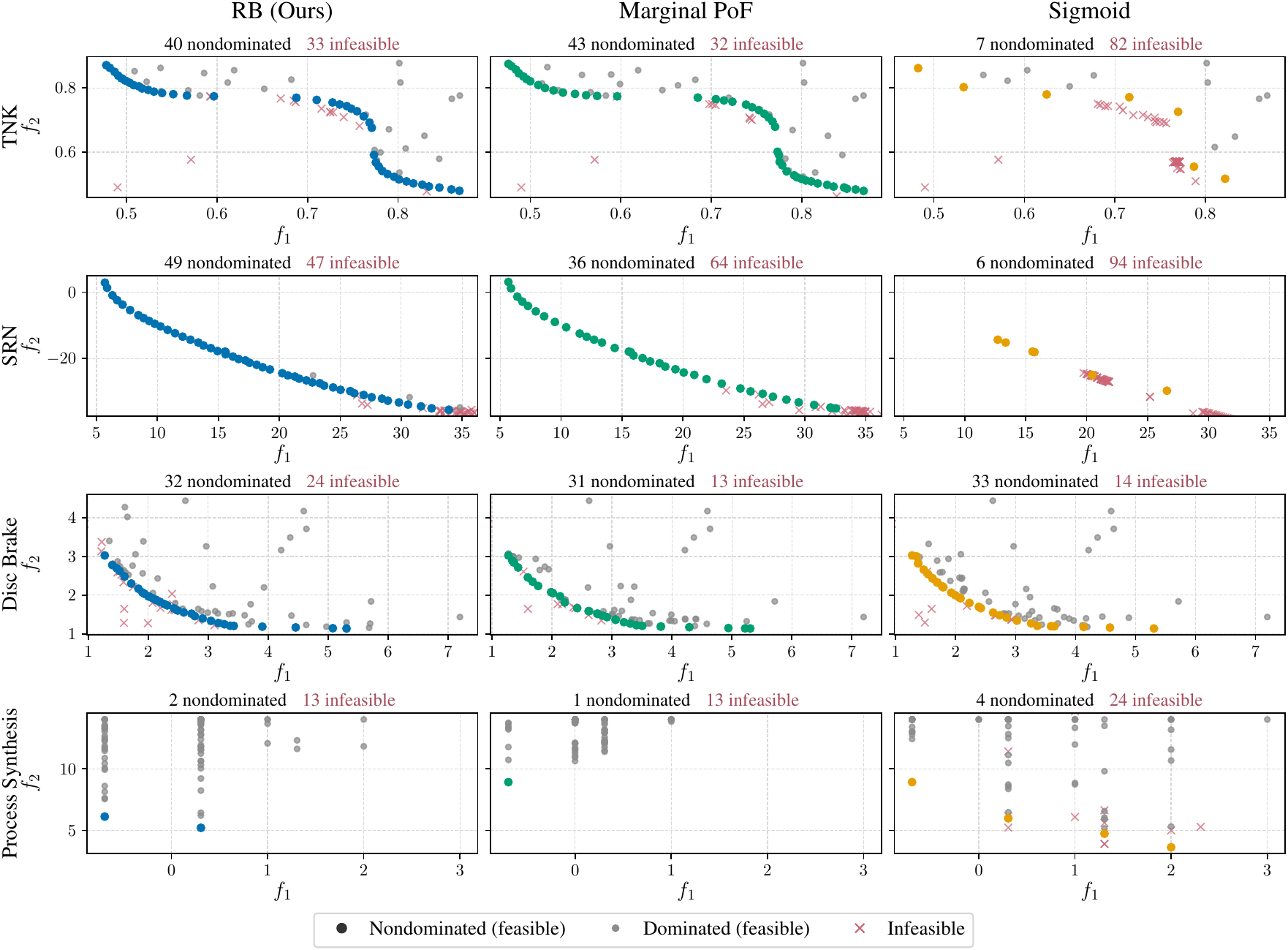}

  \vspace{2mm}
  \includegraphics[width=\linewidth]{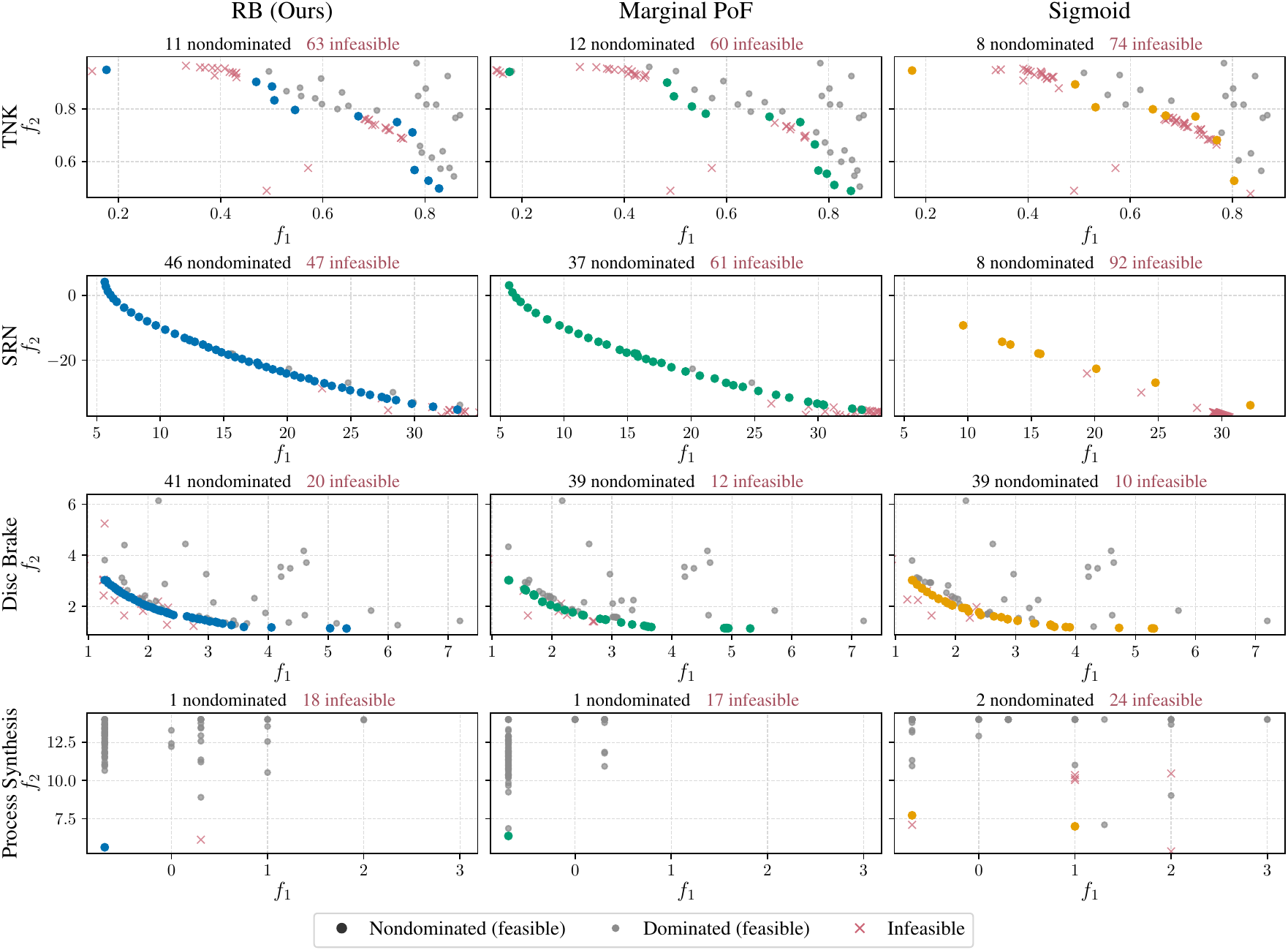}

  \vspace{-3mm}
  \caption{
    Objective-space observations after $100$ completed evaluations (seed $42$) with $Q=4$ (\textbf{Above}) and $Q=8$ (\textbf{Below}).
    Rows show TNK, SRN, Disc Brake, and Process Synthesis; columns show RB (Ours), marginal PoF, and sigmoid with $\tau=10^{-2}$.
    Colored points show distinct nondominated feasible objective vectors, gray points show dominated feasible observations, and red crosses show infeasible observations.
    Counts above each panel report distinct nondominated feasible observations (black) and all infeasible observations (red), including those outside the displayed ranges.
  }
  \label{fig:pareto-fronts-q4-q8}
\end{figure}

\begin{figure}[!p]
  \centering
  \vspace{-4mm}
  \includegraphics[width=\linewidth]{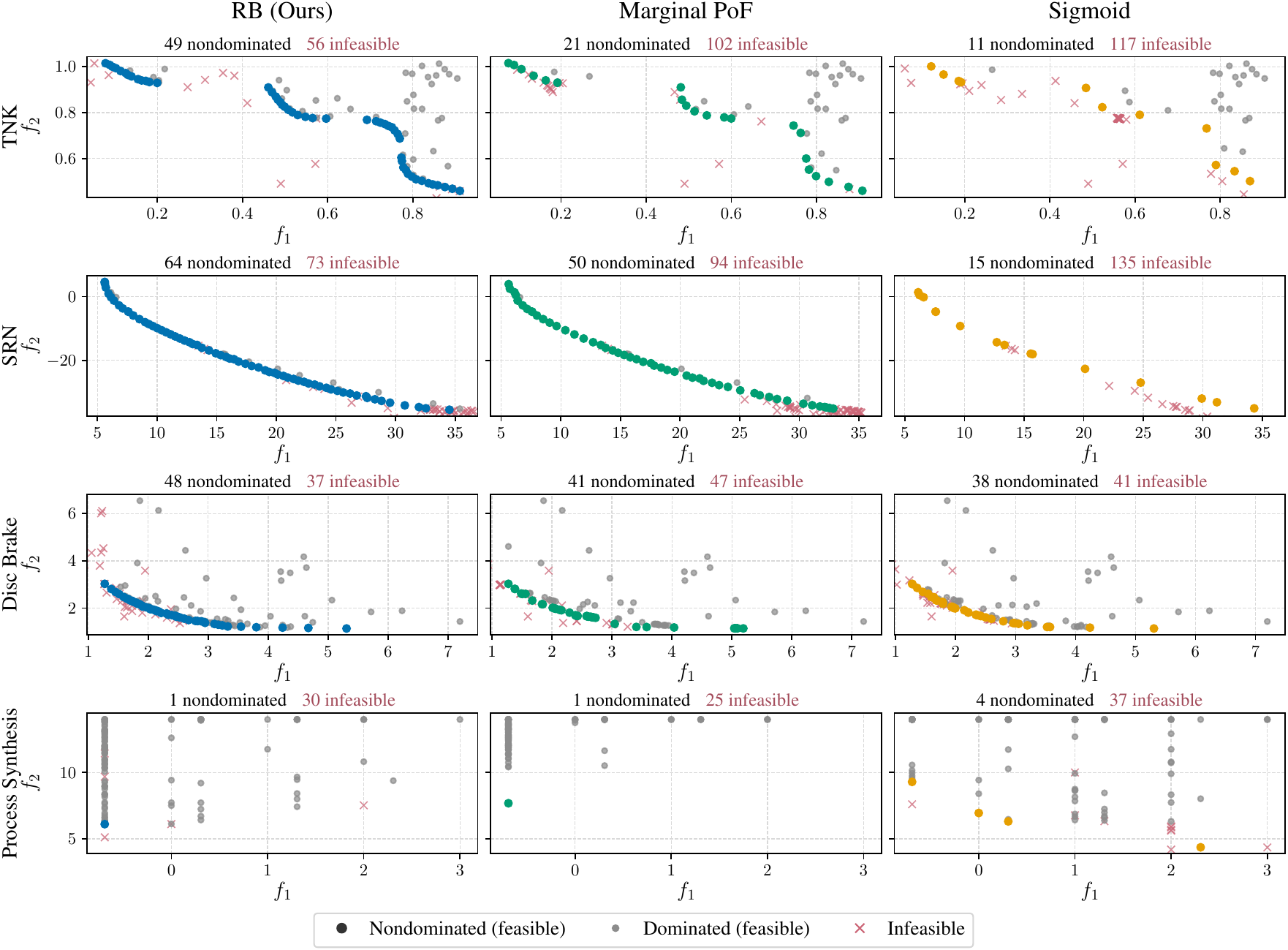}

  \vspace{2mm}
  \includegraphics[width=\linewidth]{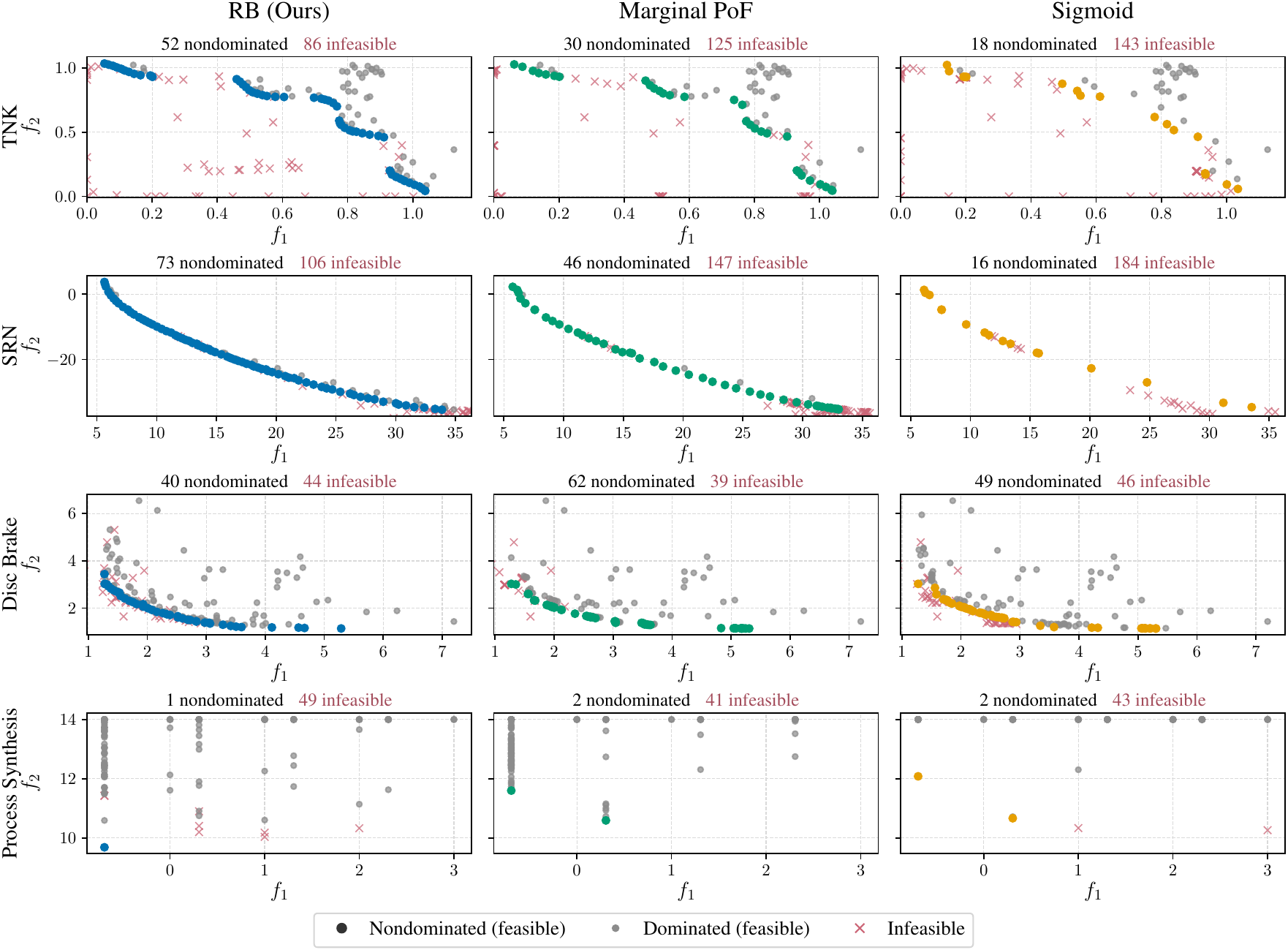}

  \vspace{-3mm}
  \caption{
    Objective-space observations after $100$ completed evaluations (seed $42$) with $Q=16$ (\textbf{Above}) and $Q=32$ (\textbf{Below}).
    Rows show TNK, SRN, Disc Brake, and Process Synthesis; columns show RB (Ours), marginal PoF, and sigmoid with $\tau=10^{-2}$.
    Colored points show distinct nondominated feasible objective vectors, gray points show dominated feasible observations, and red crosses show infeasible observations.
    Counts above each panel report distinct nondominated feasible observations (black) and all infeasible observations (red), including those outside the displayed ranges.
  }
  \label{fig:pareto-fronts-q16-q32}
\end{figure}

\subsection{Pareto-Front Visualizations}
\label{sec:pareto-fronts}

\Cref{fig:pareto-fronts-q4-q8,fig:pareto-fronts-q16-q32} compare the observations obtained with seed $42$ at the evaluation budgets used in \Cref{fig:hv-workers}.
Compared with the sigmoid approach, RB collects more distinct nondominated feasible points in many settings, with visibly denser front coverage on TNK and SRN.
On these two problems, the sigmoid approach also makes substantially more infeasible evaluations, many of which cluster tightly at nearly identical objective-space locations.
These patterns are consistent with the sigmoid bias in \Cref{prop:method-sigmoid-smoothing-bias}, illustrated in \Cref{fig:tnk-acqf-q4}, and the HV stagnation in \Cref{fig:hv-workers}.
Even as repeated violations make the GP confidently predict infeasibility, sigmoid relaxation can retain a spurious positive feasibility weight, leaving candidates with large HVI attractive and inducing further evaluations of similar infeasible points.

The comparison with marginal PoF further highlights RB's advantage at larger batch sizes.
Across many settings on TNK and SRN, RB obtains more nondominated feasible points and makes fewer infeasible evaluations, with differences generally becoming more pronounced at $Q=16,32$ than at $Q=4,8$.
This is consistent with the marginal-PoF bias discussed in \Cref{thm:method-marginal-pof-bias,fig:tnk-q16-pof-landscape}: the candidate's HVI and feasibility are dependent through the running-point fantasies.
Marginal PoF ignores this dependence and can overestimate candidates near running points, whereas RB preserves it through conditional feasibility weighting.

\section{Limitations}
\label{sec:limitations}

\paragraph{Experiment Coverage.}
The scope of this paper is to verify the unbiased PoF estimation, so our experiments focused on problems with rather strict constraints.
Although we used two high-dimensional problems with up to $30$ dimensions, the optimizations have not converged within the budget, so more function calls are needed for detailed analysis.
Additionally, although the theoretical guarantees of the RB approach extend to correlated outputs and joint batch optimization, we have not empirically evaluated the RB approach with joint batch optimization, and the RB approach with multi-output GP is tested only on a small scale.
We instead focused on the combination of independent GPs and sequential greedy, which is the most practically relevant setup based on the literature~\citep{zhang2023dependence,wilson2018maximizing,wada2019bayesian,daulton2020differentiable}.
Larger-scale experiments for these setups and evaluations on many-objective and noisy problems are left for future work.

\end{document}